\documentclass[letterpaper]{article}
\usepackage[preprint]{aaai2027}
\usepackage[hyphens]{url}
\usepackage{graphicx}
\usepackage{natbib}
\usepackage{caption}
\usepackage{amsmath}
\usepackage{amssymb}
\usepackage{amsthm}
\usepackage{xspace} 
\usepackage{algorithm}
\usepackage{algpseudocode}

\usepackage{newfloat}
\usepackage{listings}
\DeclareCaptionStyle{ruled}{labelfont=normalfont,labelsep=colon,strut=off}
\floatstyle{ruled}
\newfloat{listing}{tb}{lst}{}
\floatname{listing}{Listing}

\usepackage{booktabs}
\usepackage{arydshln}
\usepackage{multirow}

\title{RAEM: Retrieval-Aware Episodic Memory with Hindsight Credit Assignment for Long-Horizon Robotic Manipulation}
\author{
    Deshu Chen\textsuperscript{\rm 1,2},
    Yuchen Liu\textsuperscript{\rm 1},
    Xigui Li\textsuperscript{\rm 1,2},
    Chao Qu\textsuperscript{\rm 1,2}\corresponding,
    Yuan Qi\textsuperscript{\rm 1,2}\corresponding
}
\affiliations{
    \textsuperscript{\rm 1}Fudan University, Shanghai, China\\
    \textsuperscript{\rm 2}Shanghai Academy of Artificial Intelligence for Science, Shanghai, China\\
    22110980001@m.fudan.edu.cn, quchao@fudan.edu.cn
}

\begin{document}

\maketitle

\newcommand{\method}{\textsc{RAEM}\xspace} 

\begin{abstract}
Long-horizon manipulation requires acting on information that is no longer visible
in the current observation. We study episodic memory for hierarchical
vision--language--action policies, in which a high-level model retains keyframes
and retrieves them for later decisions. Prior systems organize memory as a flat
buffer and use task-agnostic heuristics to decide what to store, without considering
whether a frame will later be useful. We present \textbf{\textsc{RAEM}} (Retrieval-Aware Episodic
Memory), built on two ideas. First, keyframe images remain the primary episodic evidence,
while policy-generated labels and fixed text and visual representations form a lightweight
semantic index that consolidates frames by meaning rather than temporal proximity and retrieves
relevant images on demand; capacity-based eviction bounds the bank. Second, we formulate
keyframe write and release decisions as \emph{reinforcement learning} actions. An RL hindsight reward retroactively
credits a write when its stored frame is retrieved in a successful later segment,
while a storage cost encourages selective retention. We evaluate \textsc{RAEM} on two benchmarks
with complementary long-horizon memory demands: RoboMemArena contains 26 tasks across four
memory-dependent categories, while RoboMME standardizes 16 tasks spanning temporal, spatial,
object, and procedural memory. The complete system improves over the
strongest benchmark baselines: it achieves $\mathbf{50.0\%}$ TSR /
$\mathbf{63.1\%}$ CSR versus $38.5\%$ / $55.2\%$ on RoboMemArena, and
$\mathbf{41.63\%}$ versus $29.00\%$ under SimpleSG and $\mathbf{60.00\%}$ versus
$42.38\%$ under GroundedSG on RoboMME. On RoboCerebra, it further raises average
success from $16.55\%$ to $\mathbf{25.43\%}$. Under matched comparison settings, our
method outperforms symbolic and context-integrated perceptual-memory baselines.
\end{abstract}


\section{Introduction}

Long-horizon manipulation requires acting on information no longer visible in the
current observation: for example, counting poured scoops, returning to a previously
observed location, or resuming a search without revisiting inspected bins. Most
vision--language--action (VLA) policies are reactive, conditioning on the current
frame or a short recent window
\citep{pi0,kim2024openvla,intelligence2025pi05visionlanguageactionmodelopenworld};
extending that window is costly and brittle, whereas uniform subsampling can discard
task-relevant events \citep{sridhar2025memer,torne2025ptp}. History-dependent tasks therefore require scalable, selective memory.

\begin{figure*}[t]
\centering
\includegraphics[width=\textwidth]{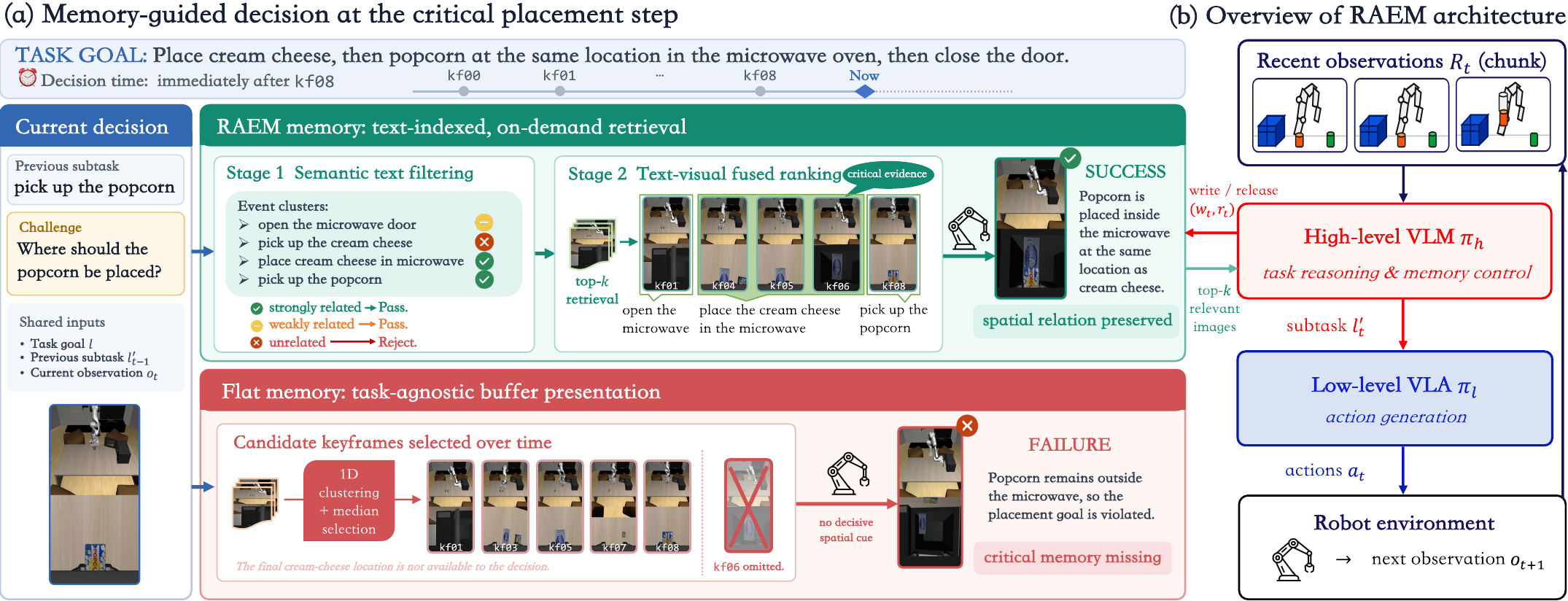}
\caption{\textbf{\method{} combines semantically indexed retrieval with learned memory control.}
\textbf{(a)} Semantic filtering and text--visual ranking recover the keyframe containing the
cream cheese's earlier location, enabling successful placement; the flat-memory baseline misses
this spatial cue.
\textbf{(b)} At each high-level step, the VLM uses recent observations and retrieved keyframes
to predict a subtask and optional memory operations, which are executed by the frozen low-level
VLA.}
\label{fig:arch}
\end{figure*}

RoboMME \citep{dai2026robomme} distinguishes three representations of robotic
memory: \emph{symbolic memory} summarizes interaction history using discrete,
non-differentiable abstractions such as language subgoals; \emph{perceptual memory}
retains visual or multimodal features from past observations; and \emph{recurrent
memory} compresses history into fixed-size latent states through recurrent updates.
Separately, it studies how differentiable memory is integrated into a VLA policy---as
input context, as a modulator of the action expert, or through a dedicated memory
expert. No single representation or integration mechanism consistently dominates
across memory demands \citep{dai2026robomme}.

We focus on hierarchical memory architectures with a \textbf{symbolic VLA
interface}: a high-level VLM reasons over visual episodic memory and communicates
memory-dependent decisions to a frozen low-level VLA exclusively through language
subtasks, which the VLA executes at high frequency
\citep{hirobot,sridhar2025memer,han2025robocerebra}. The visual episodic memory is a
bank of \emph{keyframes}: past observations retained for later VLM decisions. Existing
systems of this form differ in how they organize keyframes and select frames to retain.
Despite these differences, they share limitations in memory organization and retention,
leading to two structural gaps.

\noindent\textbf{Gap 1: naive memory organization.} Representative hierarchical keyframe
banks use flat buffers consolidated chiefly by temporal proximity
\citep{sridhar2025memer,robomemarena2025,dai2026robomme}. This can conflate adjacent
but distinct events, fails to connect recurring events, and replays accumulated
memory rather than evidence relevant to the current decision. 
Figure~\ref{fig:arch}(a) illustrates this failure: temporal clustering and median-frame selection
omit \texttt{kf06}, even though it contains the decisive spatial evidence.

\noindent\textbf{Gap 2: task-agnostic retention heuristics.} These keyframe-based
systems determine retention through \emph{task-agnostic} priors, such as subtask rules,
physical anchors, or boundaries \citep{sridhar2025memer,robomemarena2025,dai2026robomme},
rather than whether a frame benefits a later task. These heuristics also provide no
principled criterion for deleting memories that cease to be useful. Such rules can
retain salient but useless observations and are particularly weak for counting, whose
keyframes are nearly indistinguishable \citep{sridhar2025memer,robomemarena2025}.

We address both gaps with \method{} (Retrieval-Aware Episodic Memory), which couples a bounded
semantic index over visual keyframes with a high-level policy that learns write and release
operations from downstream task outcomes. A \emph{cross-segment recall reward} links a successful
later retrieval to the write that created the memory.

We implement \method{} with a single finetuned high-level VLM that jointly predicts subtasks and
memory operations. We select RoboMemArena \citep{robomemarena2025} and RoboMME
\citep{dai2026robomme} for their challenging long-horizon, memory-dependent tasks, and use
RoboCerebra to assess transfer to a distinct planner and controller. Our contributions are:

\begin{itemize}
  \item A \textbf{semantically indexed episodic memory architecture} that retains visual
  keyframes as evidence while using policy-generated labels and fixed text and visual
  representations for semantic consolidation and two-stage on-demand retrieval under a hard
  capacity bound. On RoboMemArena, it improves the no-memory hierarchy by
  $\mathbf{+16.1}$ TSR and $\mathbf{+13.0}$ CSR.
  \item A \textbf{hindsight credit assignment mechanism} that learns write and release
  operations from downstream memory utility through a cross-segment recall reward and a
  continuous storage cost; it admits bounded payout and a potential-game characterization under
  deterministic retrieval. It further improves over the ablation without recall
  credit at the same storage cost by $\mathbf{+13.0}$ TSR and $\mathbf{+7.3}$ CSR.
  \item \textbf{Strong empirical results across complementary benchmarks.} End to end, the complete system improves
  over the no-memory hierarchy by $\mathbf{+26.5}$ TSR / $\mathbf{+19.5}$ CSR on RoboMemArena,
  and raises RoboMME average success from $34.56\%$ to $\mathbf{41.63\%}$ under SimpleSG
  and from $53.81\%$ to $\mathbf{60.00\%}$ under GroundedSG. On the distinct
  RoboCerebra benchmark, it also improves average success from $16.55\%$ to
  $\mathbf{25.43\%}$, providing additional evidence of cross-benchmark generalization.
\end{itemize}


\section{Preliminaries}
\label{sec:prelim}

\noindent\textbf{Problem setting.}
We consider long-horizon, language-conditioned manipulation. Given a task instruction
$\ell$ and an observation stream $(o_1, o_2, \dots)$, a policy must produce actions that
complete the task. Each observation contains multi-view RGB images and may include
proprioception. The tasks are \emph{history-dependent}: the correct action at time $t$ may
depend on information observed earlier but no longer visible in $o_t$, such as the number
of completed scoops or an object's prior location. We use $\mathbf{R}_t$ to denote the
short window of most recent frames at step $t$.

\noindent\textbf{Hierarchical vision--language--action policies.}
A reactive network conditioned only on $o_t$ or $\mathbf{R}_t$ cannot recover information
that has left its context window. A common solution is a two-level hierarchy
\citep{hirobot,han2025robocerebra}. The high-level policy $\pi_h$, typically a finetuned
VLM, reasons at low frequency and emits a language subtask $\ell'_t$. The low-level policy
$\pi_l$ executes that subtask at high frequency. Thus, $\pi_h$ handles semantic and temporal
reasoning, while $\pi_l$ provides reactive visuomotor control. Our method adopts this
decomposition and assigns all memory reasoning to $\pi_h$.

\noindent\textbf{Keyframe memory.}
To reason over long horizons, hierarchical policies augment $\pi_h$ with an episodic memory
of past observations selected as \emph{keyframes}. These keyframes can be returned to
$\pi_h$'s context at later steps \citep{sridhar2025memer,robomemarena2025}. Such a memory
requires two design choices: which frames to retain and how to organize them for later reuse.


\section{Method}
\label{sec:method}

\method{} augments the hierarchical policy of Section~\ref{sec:prelim} with a semantically indexed
episodic memory bank $\mathcal{M}$. At each high-level step, the manager $\pi_h$ conditions on the
recent observation chunk $\mathbf{R}_t$ and top-$k$ retrieved keyframes $\mathcal{I}_t$ to predict
the next subtask $\ell'_t$ and optional keyframe write and release operations; the frozen
low-level controller $\pi_l$ then executes the subtask. Figure~\ref{fig:arch}(b) summarizes this
closed-loop architecture. Section~\ref{sec:mem-bank} describes how the bank organizes and
retrieves keyframes, and Section~\ref{sec:mem-rl} presents the objective for learning its write and
release operations.

\subsection{A Semantically Indexed Episodic Memory Bank}
\label{sec:mem-bank}

The memory bank stores keyframe images as episodic evidence and uses policy-generated semantic
labels and frozen VLM embeddings only as an index. This index supports semantic consolidation,
on-demand retrieval, and bounded storage through learned write and release actions together with
capacity-based eviction; images are never replaced by textual summaries.

\noindent\textbf{Memory representation.}
Each stored keyframe is indexed by frozen Qwen3-VL embeddings
\citep{bai2025qwen3vl}. For a two-view observation $o$ with policy-generated label $z$,
$e^{\text{vis}}=\phi_{\text{vis}}(o)$ and
$e^{\text{txt}}=\phi_{\text{txt}}(z)$ denote its visual and textual embeddings.
At retrieval, we encode the task instruction and previous subtask as
$q^{\text{txt}}=\phi_{\text{txt}}(\ell\oplus\ell'_{t-1})$ and the current observation as
$q^{\text{vis}}=\phi_{\text{vis}}(o_t)$, where $\oplus$ denotes concatenation.
All embeddings are $\ell_2$-normalized, and the encoders remain frozen during RL.

\noindent\textbf{Semantic consolidation.}
Prior flat-memory systems consolidate keyframes using temporal proximity alone:
frames within a merge distance $d$ are grouped and represented by a single frame
\citep{sridhar2025memer}, conflating adjacent but distinct events and separating
distant repetitions of the same event. We instead organize VLM-nominated writes
by their policy-generated semantic labels. A write joins the nearest semantic
cluster when its label similarity exceeds $\tau$; otherwise it starts a new
cluster. Within a cluster, gaps larger than $d$ create distinct occurrences,
while visual similarity above $\tau_v$ suppresses near-duplicate frames.
The VLM therefore controls what to write, and consolidation only organizes and
deduplicates its writes. Appendix~\ref{app:memory-algorithms} gives the complete
procedure (Algorithm~\ref{alg:consolidate}); Appendix~\ref{app:ablations}
ablates $\tau$, $d$, and $\tau_v$.

\noindent\textbf{On-demand retrieval.}
Rather than replaying the entire bank into context, as done by flat-memory systems
\citep{sridhar2025memer}, we retrieve on demand using the queries defined above; the subtask
about to be predicted is excluded to avoid circularity.
Retrieval first selects clusters whose centroids satisfy $\tau$, then ranks their frames by
$\alpha\cos(q^{\text{txt}}, e^{\text{txt}}) + (1{-}\alpha)\cos(q^{\text{vis}}, e^{\text{vis}})$,
loading only the top-$k$ images. Labels and embeddings select images but do not
enter the prompt, so attended context remains bounded independently of bank size.
Algorithm~\ref{alg:retrieve} in Appendix~\ref{app:memory-algorithms} specifies
the two stages and their fallback behavior.

\noindent\textbf{Capacity bounding.}
Unlike prior keyframe banks that grow without limit, ours enforces a capacity cap $K$. Automatic
eviction restores the bound whenever an insertion would exceed $K$. Additionally, $\pi_h$ may
emit one or more explicit \emph{release} actions to retire frames; these actions are optimized
from task outcomes as described in Section~\ref{sec:mem-rl}. The capacity cap guarantees the bound
independently of whether the policy emits release actions.

\subsection{Learning Memory Operations via Hindsight Credit Assignment}
\label{sec:mem-rl}

A frame's utility may become observable only when it supports a downstream decision long after
being written. The high-level RL policy jointly selects the next subtask, memory writes, and
releases. Task progress provides the return.

Full-task episodes preserve the task-level objective but require costly rollouts and yield long,
sparse credit-assignment paths. In our implementation, we instead collect rollouts as short
subtask segments and use hindsight credit to link successful downstream retrievals back to the
originating write decisions. Specifically, a frame receives positive memory credit when it is
retrieved in a successful later segment, while every retained frame incurs a storage cost.
Memory operations are emitted as discrete VLM tokens whose log-probabilities support
policy-gradient optimization. Freezing $\pi_l$ keeps low-level dynamics stationary.

\noindent\textbf{Supervised initialization.}
RL requires a policy that already nominates keyframes. We fine-tune the high-level VLM on
demonstrations to predict subtasks and nominate keyframes with semantic labels, using
boundary-derived heuristic annotations
\citep{hirobot,intelligence2025pi05visionlanguageactionmodelopenworld}. This warm-start fixes
only the action \emph{format}; the RL stage re-optimizes \emph{which} decisions to make.

\begin{figure}[t]
  \centering
  \includegraphics[trim=0.73621bp 1.1221bp 1.3790bp 1.1696bp,width=\linewidth]{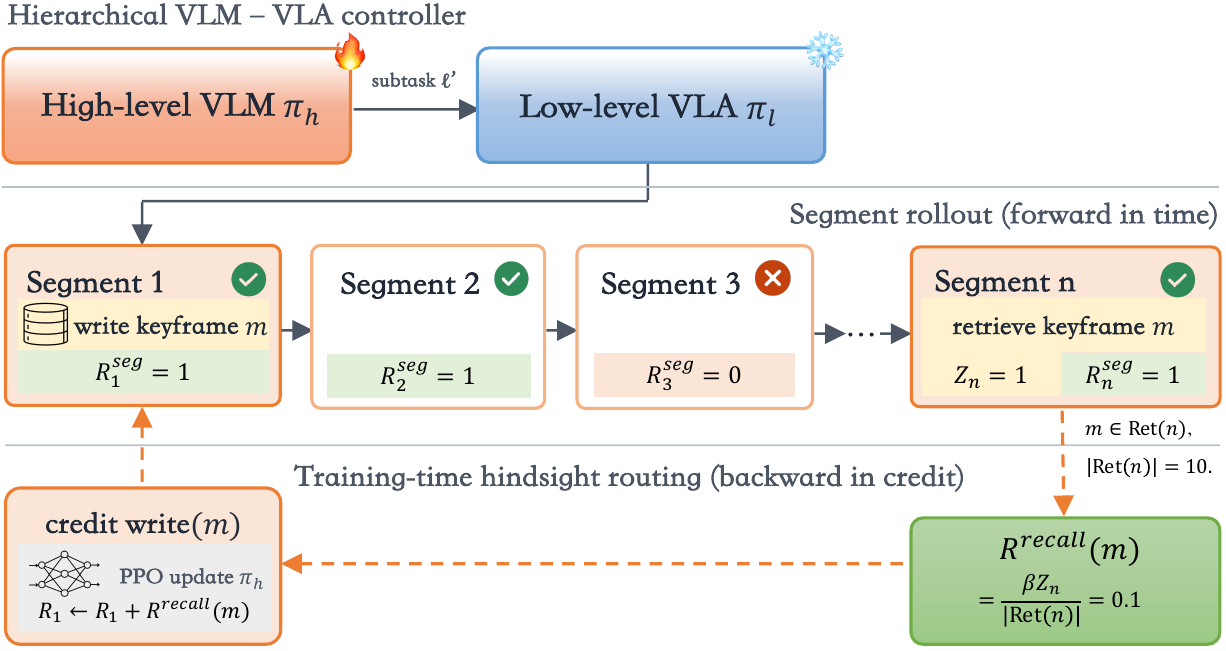}
  \caption{\textbf{Hindsight credit assignment across PPO segments.}
  A keyframe written in an earlier segment receives retrospective credit when it is retrieved
  in a successful later segment. The recall term is assigned to the originating write decision
  to update the high-level policy, while the low-level VLA remains frozen.}
  \label{fig:hindsight-credit}
\end{figure}

\noindent\textbf{Decision problem.}
At step $t$, let $\mathcal{M}_t$ denote the complete set of retained frames in the memory bank
and let $\mathcal{I}_t\subseteq\mathcal{M}_t$ denote the top-$k$ frames retrieved into the current
context. The high-level policy $\pi_h$ observes
$s^h_t=(\ell,\mathbf{R}_t,\mathcal{I}_t)$, comprising the task instruction $\ell$, the recent
frames $\mathbf{R}_t$, and the retrieved keyframes $\mathcal{I}_t$.
It emits a composite action $a^h_t = (\ell'_t, w_t, \mathbf{r}_t)$ consisting of the subtask
$\ell'_t$, an optional write $w_t$, and a variable-length release sequence
$\mathbf{r}_t=(r_{t,1},\ldots,r_{t,n_t})$ of retained-frame identifiers, where $n_t=0$ denotes no
release. The memory bank transitions deterministically via releases and consolidation.
The exact system prompt, user template, and multimodal input order are provided in
Appendix~\ref{app:prompts}.

\noindent\textbf{Hindsight credit across segments.}
To reconnect these short episodes, we augment the standard segment-completion reward with a
memory objective that combines continuous holding cost with retroactive recall credit:
\begin{equation}
\label{eq:high-level-reward}
R^h_t \;=\; R^{\text{seg}}_t + R^{\text{mem}}_t,\qquad
R^{\text{mem}}_t \;=\; -c\,\lvert\mathcal{M}_t\rvert + R^{\text{recall}}_t .
\end{equation}
The segment-completion term $R^{\text{seg}}_t$ is a sparse binary signal: $R^{\text{seg}}_t = 1$
at the final step of a segment if the subtask succeeds, and $0$ otherwise. The holding-cost term
charges a fixed per-frame cost $c>0$ proportional to the current memory size
$\lvert\mathcal{M}_t\rvert$ at each high-level step, providing continuous pressure toward selective
writes and timely releases. Applied through the standard within-segment return,
$R^{\text{seg}}$ credits the complete high-level action. Writing a frame increases subsequent
holding costs, whereas releasing it reduces future costs but precludes any recall credit the
frame might later earn.

The complementary cross-segment recall term $R^{\text{recall}}_t$ captures memory whose value
materializes only in a later segment. It is defined per stored frame $m$ and applied
retroactively to the step at which $m$ was written: when $m$ is retrieved during a subsequent
segment that succeeds, the originating write action receives
\begin{equation}
\label{eq:recall}
R^{\text{recall}}(m) \;=\; \sum_{s\,:\,m\in\mathrm{Ret}(s)} \frac{\beta\, Z_s}{\lvert\mathrm{Ret}(s)\rvert}.
\end{equation}
During each online segment, we log the step-level retrieval sets and define
$\mathrm{Ret}(s)=\bigcup_{t\in s}\mathcal{I}_t$ as the set of distinct frames retrieved at any
high-level step in $s$. Here $Z_s\in\{0,1\}$ is the segment success indicator, and $\beta>0$
scales the recall credit relative to the completion reward.
Writing $t_m$ for the step at which frame $m$ was stored, the retroactive term in
Eq.~\eqref{eq:high-level-reward} is
$R^{\text{recall}}_t=\sum_{m:t_m=t}R^{\text{recall}}(m)$.
The equal-share division distributes credit among co-retrieved frames. Together, the deferred
recall credit and continuous holding cost form the memory-management mechanism: they enable
cross-segment memory learning despite short episodes while discouraging indiscriminate storage
or retrieval. This is a deliberately conservative attribution rule: retrieval in a failed
segment, or storage without later retrieval, provides no positive recall evidence.
Figure~\ref{fig:hindsight-credit} illustrates how the reward is assigned across segments.

\noindent\textbf{Credit allocation and retention incentives.}
The equal-share rule couples two effects: each successful segment with a nonempty retrieval set
distributes a fixed recall budget $\beta$ evenly across retrieved frames because their individual
contributions are not observed, while every retained frame incurs storage cost. A frame is
therefore worth storing only if its credited future recalls offset its accumulated cost. Writing
more frames cannot create more total recall credit, and frames that are never used only add cost.

Two results make this intuition precise under deterministic top-$k$ retrieval, frozen $\pi_l$,
and the fixed-log conditions in Appendix~\ref{app:proofs}. They concern the structure of the
credit mechanism, rather than convergence of sequential PPO.

\smallskip\noindent\textbf{Proposition 1} (Budget balance).
\emph{For any segment $s$ with $\mathrm{Ret}(s)\neq\varnothing$, the total recall reward is
$\beta Z_s \le \beta$, independent of the number of stored or retrieved frames. A segment with
$\mathrm{Ret}(s)=\varnothing$ emits zero recall reward.}

\smallskip\noindent\textbf{Proposition 2} (Unused memories are discouraged).
\emph{If frame $m$ is never retrieved, i.e., $m\notin\mathrm{Ret}(s)$ for all $s$, then
$R^{\text{recall}}(m)=0$ while storing $m$ incurs a positive cumulative holding cost. Since retrieval is
deterministic under the fixed-log conditions in Appendix~\ref{app:proofs}, removing $m$ leaves
$\mathrm{Ret}(s)$ and $Z_s$ unchanged for all $s$; hence storing $m$ is strictly dominated
within this setting.}

There is also a principled reason to divide the credit evenly. If the retrieved frames are
symmetric in how they affect success and the no-memory success probability is zero, the expected
credit assigned by Eq.~\eqref{eq:recall} equals their $\beta$-scaled Shapley values. Under the
non-binding static approximation, the resulting storage game is also an exact potential game: the
incentive for one frame to enter or leave memory agrees with the change in a single shared
objective. When capacity is binding, this agreement can differ by at most one retrieved frame's
credit per affected segment.
Appendix~\ref{app:proofs} gives the proofs and precise conditions. These results explain why the
reward favors memories that contribute to later success without encouraging the bank to grow
without limit.

\begin{table*}[t]
\centering
{\small
\setlength{\tabcolsep}{2.5pt}
\begin{tabular}{@{}l cc cc cc cc cc@{}}
\toprule
& \multicolumn{2}{c}{\textbf{Transferring}} & \multicolumn{2}{c}{\textbf{Occlusion}} & \multicolumn{2}{c}{\textbf{Counting}} & \multicolumn{2}{c}{\textbf{Sequence}} & \multicolumn{2}{c}{\textbf{Avg.}} \\
\cmidrule(lr){2-3}\cmidrule(lr){4-5}\cmidrule(lr){6-7}\cmidrule(lr){8-9}\cmidrule(lr){10-11}
\textbf{Method} & TSR & CSR & TSR & CSR & TSR & CSR & TSR & CSR & TSR & CSR \\
\midrule
$\pi_{0.5}$ & 20.0 & 42.8 & 12.7 & 17.2 & 14.3 & 50.9 & 60.0 & 71.6 & 21.5 & 38.7 \\
MemER & 20.0 & 36.1 & 16.4 & 33.2 & 27.1 & 65.1 & 65.0 & 79.1 & 27.3 & 49.1 \\
PrediMem w/o PCH & 25.0 & 43.7 & 19.5 & 30.2 & 38.6 & 61.8 & 63.8 & 80.7 & 32.3 & 49.0 \\
PrediMem & 22.5 & 45.2 & \underline{27.3} & \textbf{38.4} & 45.7 & 69.3 & 72.5 & 89.5 & 38.5 & 55.2 \\
\midrule
\method{} w/o memory & 25.0\textpm{}10.3 & 41.2\textpm{}6.7 & 8.2\textpm{}1.5 & 21.0\textpm{}1.2 & 25.7\textpm{}6.0 & 60.0\textpm{}7.9 & 60.0\textpm{}0.0 & 79.2\textpm{}3.8 & 23.5\textpm{}2.3 & 43.6\textpm{}2.1 \\
\method{} w/o text index & 37.5\textpm{}6.5 & 52.8\textpm{}5.4 & 13.8\textpm{}4.8 & 22.4\textpm{}3.6 & 38.6\textpm{}6.0 & 72.5\textpm{}3.6 & 62.5\textpm{}6.5 & 83.3\textpm{}5.9 & 31.6\textpm{}2.8 & 49.9\textpm{}1.4 \\
\method{} & 53.8\textpm{}9.8 & 65.6\textpm{}5.7 & 15.0\textpm{}4.2 & 26.4\textpm{}2.2 & 48.6\textpm{}5.6 & 79.5\textpm{}2.8 & \underline{77.5}\textpm{}5.0 & \underline{90.5}\textpm{}4.4 & 39.6\textpm{}2.5 & 56.6\textpm{}1.4 \\
\method{} + RL$_{\text{Seg}}$ & \underline{57.5}\textpm{}8.9 & \underline{68.9}\textpm{}5.2 & 20.9\textpm{}5.9 & 29.9\textpm{}3.2 & \underline{54.3}\textpm{}7.4 & \underline{83.6}\textpm{}3.5 & 67.5\textpm{}6.1 & 87.9\textpm{}6.0 & \underline{42.7}\textpm{}2.3 & \underline{59.1}\textpm{}1.2 \\
\method{} + RL$_{\text{Seg+Mem}}$ & \textbf{62.5}\textpm{}4.0 & \textbf{72.9}\textpm{}3.4 & \textbf{28.2}\textpm{}5.4 & \underline{33.8}\textpm{}2.5 & \textbf{58.6}\textpm{}10.8 & \textbf{86.7}\textpm{}3.3 & \textbf{82.5}\textpm{}4.0 & \textbf{92.5}\textpm{}3.4 & \textbf{50.0}\textpm{}3.0 & \textbf{63.1}\textpm{}1.7 \\
\bottomrule
\end{tabular}%
}
\caption{\textbf{RoboMemArena comparison.} Task Success Rate (TSR) and Cumulative Success Rate
(CSR) by category and overall (\%). Results give means and standard deviations across four random
seeds, with 10 rollouts per task (260 episodes) per seed. \textbf{Bold} and \underline{underlining}
mark the best and second-best results, respectively. \method{} uses a supervised fine-tuned
high-level VLM. \method{} + RL$_{\text{Seg}}$ uses only $R^{\text{seg}}$, and
\method{} + RL$_{\text{Seg+Mem}}$ adds the full memory reward $R^{\text{mem}}$.}
\label{tab:robomemarena}
\end{table*}

\noindent\textbf{Optimization.}
We optimize $\pi_h$ with PPO \citep{schulman2017proximal}. Each subtask segment is treated as an
episode for return estimation, while the memory bank persists across segment boundaries. All
linked segments of a task rollout are collected under a fixed rollout policy before any update.
Once the rollout closes, the cumulative credit from Eq.~\eqref{eq:recall} is routed to each
frame's originating write timestep $t_m$:
\[
\widetilde R_t^h
=R_t^{\mathrm{seg}}-c|\mathcal M_t|
+\sum_{m:t_m=t}R^{\mathrm{recall}}(m).
\]
We then recompute returns and GAE within each originating segment using a value function
$V_\phi(s_t^h,j(t))$ conditioned on its segment index $j(t)$; neither bootstrapping nor
eligibility traces cross segment boundaries. With
$\rho_t(\theta)=\pi_\theta(a_t^h\mid s_t^h)/
\pi_{\mathrm{old}}(a_t^h\mid s_t^h)$, the policy loss is the standard clipped surrogate
\[
\mathcal L_{\mathrm{policy}}^{\mathrm{PPO}}
=-\frac{1}{|\mathcal B|}\sum_{t\in\mathcal B}
\min\!\left(
\rho_t\widetilde A_t,
\operatorname{clip}(\rho_t,1-\epsilon,1+\epsilon)\widetilde A_t
\right).
\]
We adapt the language backbone via LoRA \citep{hu2022lora}, retain a KL anchor to the supervised
reference, and keep the vision tower frozen. Appendix~\ref{app:impl} gives the value target,
delayed buffer, and update procedure.


\section{Related Work}

We focus on symbolic memory for hierarchical manipulation. Hierarchical VLA
systems pair a high-level VLM that emits subtasks with a low-level policy that executes
them \citep{hirobot,han2025robocerebra}; Hi Robot provides this architectural precedent
rather than an episodic-memory baseline. HiMe instead assigns
prompted plan generation and cross-modal memory editing to a separate Planner, while a
Sentry judges completion of the current Planner-generated subtask and triggers replanning
\citep{ji2026hime}. To extend their horizon,
MemER stores temporally consolidated visual keyframes \citep{sridhar2025memer},
PrediMem uses predictive coding to detect physical transitions
\citep{robomemarena2025}. These approaches establish the value of retained visual
evidence, but organize memory primarily through temporal consolidation or detected
physical transitions rather than a bounded semantic index with outcome-trained write
and release operations. Action-level alternatives encode history as mixed video--text
memory in MEM \citep{torne2026mem}, perceptual--cognitive or moment tokens in
MemoryVLA and HAMLET \citep{shi2025memoryvla,koo2025hamlet}, dual local--global
features in DualMemoryVLA \citep{li2026dualmemoryvla}, recurrent states in MTIL
\citep{zhou2025mtil}, or selectively retrieved latent histories in GMP and HALO
\citep{gao2026gmp,shah2026halo}.
MemoryVLA \citep{shi2025memoryvla} retrieves relevant history and consolidates temporally
adjacent, semantically similar tokens for its action expert.
In contrast, \method{} keeps the action-level VLA frozen and manages a bounded bank of
discrete visual keyframes in the high-level VLM context, with write and release
decisions trained from downstream memory utility.
Perceptual-memory methods inject visual features directly into the action expert
\citep{fang2025sam2act,dai2026robomme}.

Differentiable memories such as Neural Turing Machines and Differentiable Neural
Computers learn soft addressing over fixed-size slots
\citep{graves2014ntm,graves2016dnc}, whereas our memory consists of discrete,
variable-length visual keyframes. More recent RL methods learn operations over text
memory, frame stacks, or summary tokens
\citep{yan2025memoryr1,tasse2025beyond,gupta2025memo}, whereas MemPO optimizes a
self-memory policy for long-horizon agents \citep{mempo2026}.
Fine-Mem \citep{ma2026finemem} attributes rewards to memory operations based on evidence used
in language-agent reasoning, a related approach to crediting earlier writes in \method{}.
These methods study
learned memory management in language-agent, navigation, or general non-Markovian
settings rather than hierarchical robotic manipulation. They motivate adaptive memory
control, while our setting asks how the downstream utility of a recalled visual
keyframe can be attributed to the earlier action that created it.

Retrospective learning has also been used to address sparse rewards in
goal-conditioned control. Hindsight Experience Replay relabels trajectories with
goals that were achieved and recomputes their rewards
\citep{andrychowicz2017her}. Our setting retains the original task goal: a successful
later retrieval instead provides evidence about the utility of the originating memory
write. \method{} uses this evidence to learn write and release decisions for persistent
visual episodic memory, together with a storage cost and a capacity bound.


\section{Experiments}
\label{sec:exp}

We evaluate \method{} along three dimensions: structured retrieval, memory-aware credit
assignment, and generalization across benchmarks and control interfaces. We isolate structured
retrieval on RoboMemArena and evaluate memory-aware credit assignment on both RoboMemArena and
RoboMME; cross-interface evaluation on RoboMME and transfer to RoboCerebra assess generalization.

\subsection{Experimental Setup}

\noindent\textbf{Benchmarks and metrics.}
We evaluate on RoboMemArena and RoboMME because they provide challenging long-horizon memory
tasks: RoboMemArena averages over 1,000 steps per task with $68.9\%$ history-dependent subtasks,
while RoboMME spans event ordering, tracking under occlusion and scene changes, cross-time
reference, and demonstrated-motion reproduction
\citep{robomemarena2025,dai2026robomme}.
\textbf{RoboMemArena} \citep{robomemarena2025} provides memory-demanding tasks spanning Transferring, Occlusion,
Counting, and Sequence categories. We report two metrics: Cumulative Success Rate, or CSR,
defined as the fraction of intermediate verification steps passed across all episodes, and Task
Success Rate, or TSR, defined as the fraction of episodes in which the full task is completed.
\textbf{RoboMME} \citep{dai2026robomme} spans 16 tasks organized into Counting, Permanence,
Reference, and Imitation suites, and studies how memory representations and integration strategies
interact with a $\pi_{0.5}$ backbone. Finally, \textbf{RoboCerebra}
\citep{han2025robocerebra} evaluates high-level planning across six long-horizon categories,
reporting per-type and average success. Within each benchmark, all \method{} variants share the backbone,
low-level policy, evaluation protocol, and code base. Cross-memory comparisons use
benchmark settings and match the integration interface where applicable.

\noindent\textbf{Ablation design.}
We conduct controlled architecture and learning-objective ablations. For architecture, the
\emph{w/o memory} variant runs the hierarchy without keyframe memory, while \emph{w/o text index}
retains visual keyframes in an unstructured buffer but removes their semantic organization.
\method{} instead uses short semantic labels to organize and retrieve the retained images. All
three variants are trained without RL, isolating the effects of visual evidence and semantic
organization. Appendix~\ref{app:text-summary} tests adding retrieved frames' subtask summaries to the VLM context.

For learning objectives, \method{} denotes the SFT model, whereas
\method{} + RL$_{\text{Seg}}$ optimizes the complete high-level decision using only
$R^{\text{seg}}$. The full model, \method{} + RL$_{\text{Seg+Mem}}$, adds
$R^{\text{mem}}=-c|\mathcal{M}|+R^{\text{recall}}$. This progression separates the benefit of
local segment feedback from the joint contribution of storage cost and cross-segment hindsight
recall credit. Additional hyperparameter ablations are reported in
Appendix~\ref{app:hyperparameter-ablations}.

\noindent\textbf{Models and training protocol.}
The high-level policy $\pi_h$ is built on Qwen3-VL-8B for RoboMemArena and RoboCerebra, and
Qwen3-VL-4B for RoboMME \citep{bai2025qwen3vl}, with the same backbone used by all variants
within each benchmark for fair comparison. Each benchmark retains its default low-level
controller $\pi_l$: $\pi_{0.5}$ for RoboMemArena and RoboMME, and OpenVLA-7B for RoboCerebra.
The corresponding policy backbones are described in
\citet{intelligence2025pi05visionlanguageactionmodelopenworld} and
\citet{kim2024openvla}, respectively.
The low-level controller and vision tower remain frozen. SFT updates the full language backbone,
while the subsequent PPO stage adapts it with LoRA per subtask segment. All memory-bank and reward
hyperparameters are fixed to a single setting across the three benchmarks without per-task tuning.
Their values and sensitivity analyses are reported in Appendices~\ref{app:impl}
and~\ref{app:hyperparameter-ablations}; the exact system prompt and multimodal input construction are provided in
Appendix~\ref{app:prompts}.

\subsection{Does Structured Retrieval Improve Memory Use?}

We first isolate the representation component while holding the learning procedure fixed. As shown
in Table~\ref{tab:robomemarena}, removing keyframes leaves the hierarchy at
$43.6$ CSR and $23.5$ TSR. Retaining keyframes in an unstructured visual buffer raises these
scores to $49.9$ CSR and $31.6$ TSR, showing that explicit past evidence helps beyond hierarchical
planning alone. Adding the complete semantic organization and retrieval mechanism further raises
performance to $56.6$ CSR and $39.6$ TSR. This ablation establishes the joint benefit of semantic
consolidation and retrieval rather than separating the two operations. The two increments therefore
play complementary roles: visual history restores evidence that is absent from the current
observation, while semantic organization makes that growing history usable at decision time.

Beyond this controlled ablation, the same SFT-only model exceeds MemER
($49.1$ CSR, $27.3$ TSR) and full PrediMem ($55.2$ CSR, $38.5$ TSR). Unlike PrediMem, this gain is
achieved without an auxiliary predictive-coding head, indicating that organizing and retrieving
retained evidence is itself a competitive design. Supporting ablations show that performance
plateaus under bounded retrieval and storage budgets
(Appendix~\ref{app:hyperparameter-ablations}) and that adding
subtask summaries to the retrieved images brings no consistent aggregate benefit
(Appendix~\ref{app:text-summary}), consistent with the modality ablation of
MemER~\citep{sridhar2025memer}.

\begin{table*}[t]
\centering
{\normalsize
\setlength{\tabcolsep}{6pt}
\begin{tabular}{c l ccccc}
\toprule
\textbf{Setting} & \textbf{Method} & \textbf{Counting} & \textbf{Permanence} & \textbf{Reference} & \textbf{Imitation} & \textbf{Avg.} \\
\midrule
\multirow{5}{*}{\emph{SimpleSG}} & Gemini & $39.00 \pm 0.71$ & $13.50 \pm 1.41$ & $22.50 \pm 0.71$ & $18.00 \pm 0.00$ & $23.25 \pm 0.35$ \\
& QwenVL & $44.61 \pm 0.89$ & $19.61 \pm 2.32$ & $25.22 \pm 2.02$ & $26.56 \pm 2.92$ & $29.00 \pm 0.39$ \\
& \method{} & $64.25 \pm 6.47$ & $16.25 \pm 2.16$ & $27.75 \pm 2.30$ & $30.00 \pm 1.74$ & $34.56 \pm 3.16$ \\
& \method{} + RL$_{\text{Seg}}$ & $\underline{72.50} \pm 5.96$ & $\underline{19.75} \pm 3.50$ & $\underline{30.00} \pm 3.64$ & $\underline{32.50} \pm 2.03$ & $\underline{38.69} \pm 3.78$ \\
& \method{} + RL$_{\text{Seg+Mem}}$ & $\boldsymbol{76.00} \pm 5.73$ & $\boldsymbol{23.50} \pm 3.28$ & $\boldsymbol{32.00} \pm 3.22$ & $\boldsymbol{35.00} \pm 1.39$ & $\boldsymbol{41.63} \pm 3.40$ \\
\midrule
\multirow{6}{*}{\emph{GroundedSG}} & Gemini & $12.75 \pm 2.47$ & $15.75 \pm 0.35$ & $11.25 \pm 0.35$ & $6.50 \pm 2.12$ & $11.56 \pm 0.97$ \\
& QwenVL & $38.00 \pm 1.73$ & $39.34 \pm 1.76$ & $31.56 \pm 1.50$ & $21.89 \pm 2.04$ & $32.70 \pm 0.61$ \\
& MemER & $48.83 \pm 3.33$ & $53.17 \pm 0.29$ & $38.00 \pm 2.18$ & $29.50 \pm 2.18$ & $42.38 \pm 0.33$ \\
& \method{} & $68.50 \pm 2.80$ & $66.00 \pm 2.08$ & $48.25 \pm 0.77$ & $32.50 \pm 1.95$ & $53.81 \pm 1.90$ \\
& \method{} + RL$_{\text{Seg}}$ & $\underline{71.00} \pm 4.00$ & $\underline{67.50} \pm 2.24$ & $\underline{51.75} \pm 1.17$ & $\underline{35.75} \pm 2.61$ & $\underline{56.50} \pm 2.51$ \\
& \method{} + RL$_{\text{Seg+Mem}}$ & $\boldsymbol{75.00} \pm 2.66$ & $\boldsymbol{69.50} \pm 1.02$ & $\boldsymbol{56.50} \pm 1.19$ & $\boldsymbol{39.00} \pm 2.20$ & $\boldsymbol{60.00} \pm 1.77$ \\
\hdashline
\multirow{3}{*}{\shortstack[c]{\emph{Perceptual}\\\emph{Memory}}} & SAM2Act+ & $35.33 \pm 2.11$ & $26.00 \pm 1.90$ & $16.83 \pm 2.70$ & $7.33 \pm 0.58$ & $21.37 \pm 1.82$ \\
& TokenDrop+Context & $57.89 \pm 2.03$ & $26.89 \pm 1.93$ & $23.72 \pm 1.08$ & $29.50 \pm 1.72$ & $34.50 \pm 0.89$ \\
& FrameSamp+Context & $50.14 \pm 4.50$ & $23.31 \pm 1.60$ & $20.95 \pm 1.25$ & $28.33 \pm 2.54$ & $30.68 \pm 1.17$ \\
\bottomrule
\end{tabular}%
}
\caption{\textbf{RoboMME comparison.} Task success rates (\%) by suite and overall.
\method{} means and standard deviations use the last three checkpoints for each of four random
seeds (12 runs), with 50 episodes per task (800 per run across 16 tasks). TokenDrop and FrameSamp
use the matched memory-as-context interface. \textbf{Bold} and \underline{underlining} mark the
best and second-best results, respectively. SimpleSG is ranked separately, and GroundedSG and
perceptual memory are ranked jointly.}
\label{tab:robomme}
\end{table*}

\subsection{Does Memory-Aware Credit Assignment Learn Long-Term Utility?}

Segment-level PPO supplies local task credit to the complete high-level decision, including its
subtask, write, and release components, but its return terminates at the segment boundary.
Consequently, it cannot directly assign a successful later use of memory to the earlier decision
that wrote it. We therefore evaluate the two learning stages on both RoboMemArena and RoboMME.

\noindent\textbf{Local segment feedback improves composite decisions.}
Starting from the same structured visual memory, \method{} + RL$_{\text{Seg}}$ raises CSR from
$56.6$ to $59.1$ and TSR from $39.6$ to $42.7$ on RoboMemArena. Thus, even without a
memory-specific reward, local segment-completion feedback improves the composite high-level
policy.

\noindent\textbf{The complete memory objective adds long-term utility.}
Adding retention pressure and cross-segment hindsight recall credit provides a further
$\mathbf{+4.0}$ CSR and $\mathbf{+7.3}$ TSR over \method{} + RL$_{\text{Seg}}$.
\method{} + RL$_{\text{Seg+Mem}}$ consequently reaches $\mathbf{63.1}$ CSR and
$\mathbf{50.0}$ TSR, surpassing PrediMem by $\mathbf{+7.9}$ CSR. This comparison measures the
joint contribution of the two memory terms.

\noindent\textbf{Hyperparameter ablations.}
Appendix~\ref{app:hyperparameter-ablations} varies the reward coefficients $(\beta,c)$,
retrieval budget $k$,
memory capacity $K$, semantic consolidation threshold $\tau$, text--visual fusion weight
$\alpha$, and write-time consolidation parameters $(d,\tau_v)$, including settings that disable
recall credit or the capacity bound. Appendix~\ref{app:memory-diagnostics} reports retrieved-frame masking,
release and filtering ablations, and memory-bank statistics.

The complete objective improves TSR across all four RoboMemArena categories. Relative to
\method{} + RL$_{\text{Seg}}$, gains are $+5.0$, $+7.3$, $+4.3$, and $+15.0$ on Transferring,
Occlusion, Counting, and Sequence, respectively. The largest gain occurs on Sequence, where
successful decisions depend strongly on preserving the order of earlier events. The qualitative
trace in Figure~\ref{fig:memory-trace} (Appendix~\ref{app:memory-lifecycle}) illustrates learned
memory management on RoboMemArena Task~26: the manager releases obsolete evidence while retaining
and later reusing the keyframe required by a downstream decision.

\noindent\textbf{Consistent gains on RoboMME.}
The same learning progression holds on a second benchmark and under both of its control interfaces.
As reported in Table~\ref{tab:robomme}, SFT, RL$_{\text{Seg}}$, and
RL$_{\text{Seg+Mem}}$ achieve average success rates of $34.56$, $38.69$, and
$\mathbf{41.63}$ under SimpleSG, and $53.81$, $56.50$, and $\mathbf{60.00}$ under GroundedSG,
respectively. This agreement provides complementary evidence that the complete memory objective
improves long-term memory management beyond the RoboMemArena task distribution. The largest
SimpleSG improvement from SFT to the complete objective occurs on Counting, while GroundedSG shows
consistent gains across Counting, Permanence, and Reference.

\subsection{Does Learned Memory Management Generalize?}

\noindent\textbf{Generalization across control interfaces.}
RoboMME provides two subgoal interfaces: SimpleSG, where the high level emits a plain-language
subtask, and GroundedSG, where it also outputs a bounding box to guide the low-level VLA.
Table~\ref{tab:robomme} reports per-suite success under both settings. We additionally compare
against SAM2Act+, a perceptual-memory policy for spatial memory \citep{fang2025sam2act}, and the
benchmark's TokenDrop and FrameSamp baselines. Because \method{} injects retrieved memory into the
VLM context, we use the corresponding memory-as-context variants for a like-for-like comparison.

Under SimpleSG, the full manager reaches $\mathbf{41.63}$ average success, compared with $29.00$
for QwenVL. Under GroundedSG, it surpasses MemER by $\mathbf{+17.62}$ average success and the
strongest context-integrated perceptual baseline, TokenDrop+Context, by $\mathbf{+25.50}$. It leads
this matched comparison on every suite. The largest gain over MemER is on Counting ($75.00\%$ vs.\ $48.83\%$,
$+26.17$ percentage points). Permanence also improves substantially
($69.50$ versus $53.17$). These patterns indicate that managed visual evidence is particularly
useful when later decisions require re-identification and spatial grounding.

The integration qualifier is important: the original benchmark reports $51.39$ on Imitation for
FrameSamp+Modul, above the full model at $39.00$, but under a different feature-modulation interface.
This result suggests that language-level memory remains limited on tasks requiring fine-grained
motion information.

\noindent\textbf{Cross-benchmark transfer.}
Finally, we evaluate transfer to RoboCerebra, which introduces a distinct planning-task
distribution and replaces the frozen low-level controller with OpenVLA. The complete manager
achieves $\mathbf{25.43\%}$ average success, compared with
$16.55\%$ for the published hierarchical baseline and $20.67\%$ for its SFT initialization. This
result provides additional evidence of cross-benchmark generalization. Its largest separation from
the published hierarchy occurs under Memory Exploration, where later plans must depend on the
realized interaction history. The full per-setting comparison appears in
Appendix~\ref{app:robocerebra-results}.


\section{Conclusion}

We presented \method{}, a hierarchical VLA system that retains keyframe images as episodic
evidence and organizes them with a lightweight semantic index built from policy-generated labels
and fixed text and visual representations. The semantically indexed memory bank consolidates
keyframes by event meaning, retrieves a fixed-size set of relevant images on demand, and uses
capacity-based eviction to enforce a hard bound. Through reinforcement learning with a
cross-segment recall reward and storage cost, the high-level policy learns write and release
decisions jointly, with cross-segment recall credit routed to the originating write timestep.

Experiments across three benchmarks quantify both contributions. On RoboMemArena, semantically
indexed episodic memory improves the no-memory hierarchy by $\mathbf{+16.1}$ TSR /
$\mathbf{+13.0}$ CSR. At fixed storage cost, enabling hindsight recall improves TSR by
$\mathbf{13.0}$ points and CSR by $\mathbf{7.3}$ points (Table~\ref{tab:abl-beta-c}). End to end, the complete system improves over the no-memory hierarchy by
$\mathbf{+26.5}$ TSR / $\mathbf{+19.5}$ CSR. Relative to \method{}, the full model raises RoboMME
average success from $34.56\%$ to $\mathbf{41.63\%}$ under SimpleSG and from $53.81\%$ to
$\mathbf{60.00\%}$ under GroundedSG. Under matched context integration, the full model leads the
overall RoboMME comparison. The supplementary RoboCerebra evaluation provides additional
evidence of transfer to a distinct high-level planner and controller.

\noindent\textbf{Limitations and future work.}
Language subgoals cannot convey fine-grained motion, limiting imitation-style tasks. Future work
should integrate memory into VLA backbones and jointly train manager and policy. Evaluation
remains limited to benchmarks and fixed controllers; real-robot transfer and
robustness to imperfect labels warrant further study.

\section*{Acknowledgments}
This work was supported by the National Natural Science Foundation of China
(Grant Nos.~82394432 and 92249302) and the Shanghai Municipal Science and Technology
Major Project (Grant No.~2023SHZDZX02).

\bibliography{aaai2027}

\begin{thebibliography}{32}
\providecommand{\natexlab}[1]{#1}

\bibitem[{Andrychowicz et~al.(2017)Andrychowicz, Wolski, Ray, Schneider, Fong,
  Welinder, McGrew, Tobin, Abbeel, and Zaremba}]{andrychowicz2017her}
Andrychowicz, M.; Wolski, F.; Ray, A.; Schneider, J.; Fong, R.; Welinder, P.;
  McGrew, B.; Tobin, J.; Abbeel, P.; and Zaremba, W. 2017.
\newblock Hindsight Experience Replay.
\newblock In \emph{Advances in Neural Information Processing Systems
  (NeurIPS)}.

\bibitem[{Bai et~al.(2025)Bai, Cai, Chen, Chen et~al.}]{bai2025qwen3vl}
Bai, S.; Cai, Y.; Chen, R.; Chen, K.; et~al. 2025.
\newblock Qwen3-VL Technical Report.
\newblock \emph{arXiv preprint arXiv:2511.21631}.

\bibitem[{Black et~al.(2025)Black, Brown, Darpinian, Dhabalia, Driess, Esmail,
  Equi, Finn, Fusai, Ghosh, Groom, Hausman, Ichter, Levine, Pertsch
  et~al.}]{intelligence2025pi05visionlanguageactionmodelopenworld}
Black, K.; Brown, N.; Darpinian, J.; Dhabalia, K.; Driess, D.; Esmail, A.;
  Equi, M.~R.; Finn, C.; Fusai, N.; Ghosh, D.; Groom, L.; Hausman, K.; Ichter,
  B.; Levine, S.; Pertsch, K.; et~al. 2025.
\newblock $\pi_{0.5}$: a Vision-Language-Action Model with Open-World
  Generalization.
\newblock In Lim, J.; Song, S.; and Park, H.-W., eds., \emph{Proceedings of the
  9th Conference on Robot Learning}, volume 305 of \emph{Proceedings of Machine
  Learning Research}, 17--40. PMLR.

\bibitem[{Black et~al.(2024)Black, Brown, Driess, Esmail, Equi, Finn, Fusai,
  Groom, Hausman, Ichter et~al.}]{pi0}
Black, K.; Brown, N.; Driess, D.; Esmail, A.; Equi, M.; Finn, C.; Fusai, N.;
  Groom, L.; Hausman, K.; Ichter, B.; et~al. 2024.
\newblock $\pi_0$: A Vision-Language-Action Flow Model for General Robot
  Control.
\newblock \emph{Robotics: Science and Systems (RSS)}.

\bibitem[{Dai et~al.(2026)Dai, Fu, Lee, Liu, Zhang, Yang, Finn, Fazeli, and
  Chai}]{dai2026robomme}
Dai, Y.; Fu, H.; Lee, J.; Liu, Y.; Zhang, H.; Yang, J.; Finn, C.; Fazeli, N.;
  and Chai, J. 2026.
\newblock RoboMME: Benchmarking and Understanding Memory for Robotic Generalist
  Policies.
\newblock \emph{arXiv preprint arXiv:2603.04639}.

\bibitem[{Fang et~al.(2025)Fang, Grotz, Pumacay, Wang, Fox, Krishna, and
  Duan}]{fang2025sam2act}
Fang, H.; Grotz, M.; Pumacay, W.; Wang, Y.~R.; Fox, D.; Krishna, R.; and Duan,
  J. 2025.
\newblock {SAM2Act}: Integrating Visual Foundation Model with a Memory
  Architecture for Robotic Manipulation.
\newblock In \emph{Proceedings of the 42nd International Conference on Machine
  Learning}.

\bibitem[{Gao et~al.(2026)Gao, Liu, Li, and Song}]{gao2026gmp}
Gao, Y.; Liu, J.; Li, S.; and Song, S. 2026.
\newblock Gated Memory Policy.
\newblock \emph{arXiv preprint arXiv:2604.18933}.

\bibitem[{Graves, Wayne, and Danihelka(2014)}]{graves2014ntm}
Graves, A.; Wayne, G.; and Danihelka, I. 2014.
\newblock Neural Turing Machines.
\newblock \emph{arXiv preprint arXiv:1410.5401}.

\bibitem[{Graves et~al.(2016)Graves, Wayne, Reynolds, Harley, Danihelka,
  Grabska-Barwi{\'n}ska, Colmenarejo, Grefenstette, Ramalho, Agapiou
  et~al.}]{graves2016dnc}
Graves, A.; Wayne, G.; Reynolds, M.; Harley, T.; Danihelka, I.;
  Grabska-Barwi{\'n}ska, A.; Colmenarejo, S.~G.; Grefenstette, E.; Ramalho, T.;
  Agapiou, J.; et~al. 2016.
\newblock Hybrid Computing Using a Neural Network with Dynamic External Memory.
\newblock \emph{Nature}, 538(7626): 471--476.

\bibitem[{Gupta et~al.(2025)Gupta, Yadav, Kira, Gal, and
  Aljundi}]{gupta2025memo}
Gupta, G.; Yadav, K.; Kira, Z.; Gal, Y.; and Aljundi, R. 2025.
\newblock Memo: Training Memory-Efficient Embodied Agents with Reinforcement
  Learning.
\newblock In \emph{Advances in Neural Information Processing Systems},
  volume~38. Curran Associates, Inc.

\bibitem[{Han et~al.(2025)Han, Qiu, Liao, Huang, Gao, Yan, and
  Liu}]{han2025robocerebra}
Han, S.; Qiu, B.; Liao, Y.; Huang, S.; Gao, C.; Yan, S.; and Liu, S. 2025.
\newblock RoboCerebra: A Large-scale Benchmark for Long-horizon Robotic
  Manipulation Evaluation.
\newblock \emph{NeurIPS Track on Datasets and Benchmarks}.

\bibitem[{Hu et~al.(2022)Hu, Shen, Wallis, Allen-Zhu, Li, Wang, Wang, and
  Chen}]{hu2022lora}
Hu, E.~J.; Shen, Y.; Wallis, P.; Allen-Zhu, Z.; Li, Y.; Wang, S.; Wang, L.; and
  Chen, W. 2022.
\newblock LoRA: Low-Rank Adaptation of Large Language Models.
\newblock In \emph{International Conference on Learning Representations
  (ICLR)}.

\bibitem[{Ji et~al.(2026)Ji, Wang, Qian, Yu, Tian, Fei, Gong, and
  Qiu}]{ji2026hime}
Ji, L.; Wang, S.; Qian, P.; Yu, X.; Tian, Y.; Fei, Z.; Gong, J.; and Qiu, X.
  2026.
\newblock {HiMe}: Hierarchical Embodied Memory for Long-Horizon
  Vision-Language-Action Control.
\newblock \emph{arXiv preprint arXiv:2607.03449}.

\bibitem[{Kim et~al.(2025)Kim, Pertsch, Karamcheti, Xiao, Balakrishna, Nair,
  Rafailov, Foster, Sanketi, Vuong et~al.}]{kim2024openvla}
Kim, M.~J.; Pertsch, K.; Karamcheti, S.; Xiao, T.; Balakrishna, A.; Nair, S.;
  Rafailov, R.; Foster, E.; Sanketi, P.; Vuong, Q.; et~al. 2025.
\newblock OpenVLA: An Open-Source Vision-Language-Action Model.
\newblock \emph{Conference on Robot Learning (CoRL)}.

\bibitem[{Koo et~al.(2026)Koo, Choi, Kim, Lee, Kim, Seo, and
  Shin}]{koo2025hamlet}
Koo, M.; Choi, D.; Kim, T.; Lee, K.; Kim, C.; Seo, Y.; and Shin, J. 2026.
\newblock {HAMLET}: Switch Your Vision-Language-Action Model into a
  History-Aware Policy.
\newblock \emph{ICLR}.

\bibitem[{Lei et~al.(2026)Lei, Song, Zhang, Pei, Chen, Yan, Zhao, Ding, Zhang,
  Huang, Wang, Wang, and Li}]{robomemarena2025}
Lei, H.; Song, W.; Zhang, H.; Pei, J.; Chen, J.; Yan, H.; Zhao, H.; Ding, P.;
  Zhang, Z.; Huang, L.; Wang, D.; Wang, Y.; and Li, H. 2026.
\newblock RoboMemArena: A Comprehensive and Challenging Robotic Memory
  Benchmark.
\newblock \emph{arXiv preprint arXiv:2605.10921}.

\bibitem[{Li et~al.(2026{\natexlab{a}})Li, Zhang, Yu, Duan, Li, Xiang, Liao,
  Guo, Li, and Suo}]{mempo2026}
Li, R.; Zhang, X.; Yu, H.; Duan, S.; Li, X.; Xiang, W.; Liao, C.; Guo, X.; Li,
  Y.; and Suo, J. 2026{\natexlab{a}}.
\newblock {MemPO}: Self-Memory Policy Optimization for Long-Horizon Agents.
\newblock \emph{arXiv preprint arXiv:2603.00680}.

\bibitem[{Li et~al.(2026{\natexlab{b}})Li, Hu, Shao, Chen, Jiang, Xie, Hao, and
  Nie}]{li2026dualmemoryvla}
Li, Z.; Hu, B.; Shao, R.; Chen, G.; Jiang, D.; Xie, P.; Hao, J.; and Nie, L.
  2026{\natexlab{b}}.
\newblock Global Prior Meets Local Consistency: Dual-Memory Augmented
  Vision-Language-Action Model for Efficient Robotic Manipulation.
\newblock \emph{arXiv preprint arXiv:2602.20200}.

\bibitem[{Ma et~al.(2026)Ma, Feng, Huang, Feng, Ma, Xu, Gao, Hao, He, and
  Qin}]{ma2026finemem}
Ma, W.; Feng, X.; Huang, L.; Feng, X.; Ma, Z.; Xu, J.; Gao, J.; Hao, J.; He,
  R.; and Qin, B. 2026.
\newblock {Fine-Mem}: Fine-Grained Feedback Alignment for Long-Horizon Memory
  Management.
\newblock In \emph{Proceedings of the 64th Annual Meeting of the Association
  for Computational Linguistics (Volume 1: Long Papers)}, 19666--19684.
  Association for Computational Linguistics.

\bibitem[{Monderer and Shapley(1996)}]{monderer1996potential}
Monderer, D.; and Shapley, L.~S. 1996.
\newblock Potential Games.
\newblock \emph{Games and Economic Behavior}, 14(1): 124--143.

\bibitem[{Rosenthal(1973)}]{rosenthal1973class}
Rosenthal, R.~W. 1973.
\newblock A Class of Games Possessing Pure-Strategy Nash Equilibria.
\newblock \emph{International Journal of Game Theory}, 2(1): 65--67.

\bibitem[{Schulman et~al.(2017)Schulman, Wolski, Dhariwal, Radford, and
  Klimov}]{schulman2017proximal}
Schulman, J.; Wolski, F.; Dhariwal, P.; Radford, A.; and Klimov, O. 2017.
\newblock Proximal Policy Optimization Algorithms.
\newblock \emph{arXiv preprint arXiv:1707.06347}.

\bibitem[{Shah et~al.(2026)Shah, Li, Bello, Zhu, and
  Mart{\'i}n-Mart{\'i}n}]{shah2026halo}
Shah, R.; Li, Y.; Bello, F.; Zhu, Y.; and Mart{\'i}n-Mart{\'i}n, R. 2026.
\newblock Memory Retrieval in Visuomotor Policies for Long-Horizon Robot
  Control.
\newblock \emph{arXiv preprint arXiv:2606.25136}.

\bibitem[{Shapley(1953)}]{shapley1953value}
Shapley, L.~S. 1953.
\newblock A Value for $n$-Person Games.
\newblock In \emph{Contributions to the Theory of Games II}, 307--317.
  Princeton University Press.

\bibitem[{Shi et~al.(2026)Shi, Xie, Liu, Sun, Liu, Wang, Zhou, Fan, Zhang, and
  Huang}]{shi2025memoryvla}
Shi, H.; Xie, B.; Liu, Y.; Sun, L.; Liu, F.; Wang, T.; Zhou, E.; Fan, H.;
  Zhang, X.; and Huang, G. 2026.
\newblock MemoryVLA: Perceptual-Cognitive Memory in Vision-Language-Action
  Models for Robotic Manipulation.
\newblock \emph{ICLR}.

\bibitem[{Shi et~al.(2025)Shi, Ichter, Equi, Ke, Pertsch, Vuong, Tanner,
  Walling, Wang, Fusai, Li-Bell, Driess, Groom, Levine, and Finn}]{hirobot}
Shi, L.~X.; Ichter, B.; Equi, M.~R.; Ke, L.; Pertsch, K.; Vuong, Q.; Tanner,
  J.; Walling, A.; Wang, H.; Fusai, N.; Li-Bell, A.; Driess, D.; Groom, L.;
  Levine, S.; and Finn, C. 2025.
\newblock Hi Robot: Open-Ended Instruction Following with Hierarchical
  Vision-Language-Action Models.
\newblock In \emph{Proceedings of the 42nd International Conference on Machine
  Learning}, Proceedings of Machine Learning Research. PMLR.

\bibitem[{Sridhar et~al.(2026)Sridhar, Pan, Sharma, and
  Finn}]{sridhar2025memer}
Sridhar, A.; Pan, J.; Sharma, S.; and Finn, C. 2026.
\newblock MemER: Scaling Up Memory for Robot Control via Experience Retrieval.
\newblock \emph{International Conference on Learning Representations (ICLR)}.

\bibitem[{Tasse et~al.(2025)Tasse, Riemer, Rosman, and
  Klinger}]{tasse2025beyond}
Tasse, G.~N.; Riemer, M.; Rosman, B.; and Klinger, T. 2025.
\newblock Beyond Sliding Windows: Learning to Manage Memory in Non-Markovian
  Environments.
\newblock \emph{arXiv preprint arXiv:2512.19154}.

\bibitem[{Torne et~al.(2026)Torne, Pertsch, Walke, Vedder, Nair, Ichter, Ren,
  Wang, Tang, Stachowicz, Dhabalia, Equi, Vuong, Springenberg, Levine, Finn,
  and Driess}]{torne2026mem}
Torne, M.; Pertsch, K.; Walke, H.; Vedder, K.; Nair, S.; Ichter, B.; Ren,
  A.~Z.; Wang, H.; Tang, J.; Stachowicz, K.; Dhabalia, K.; Equi, M.; Vuong, Q.;
  Springenberg, J.~T.; Levine, S.; Finn, C.; and Driess, D. 2026.
\newblock {MEM}: Multi-Scale Embodied Memory for Vision Language Action Models.
\newblock \emph{arXiv preprint arXiv:2603.03596}.

\bibitem[{Torne et~al.(2025)Torne, Tang, Liu, and Finn}]{torne2025ptp}
Torne, M.; Tang, A.; Liu, Y.; and Finn, C. 2025.
\newblock Learning Long-Context Diffusion Policies via Past-Token Prediction.
\newblock \emph{CoRL}.

\bibitem[{Yan et~al.(2026)Yan, Yang, Huang, Nie, Ding, Li, Ma, Bi, Kersting,
  Pan, Schuetze, Tresp, and Ma}]{yan2025memoryr1}
Yan, S.; Yang, X.; Huang, Z.; Nie, E.; Ding, Z.; Li, Z.; Ma, X.; Bi, J.;
  Kersting, K.; Pan, J.~Z.; Schuetze, H.; Tresp, V.; and Ma, Y. 2026.
\newblock Memory-R1: Enhancing Large Language Model Agents to Manage and
  Utilize Memories via Reinforcement Learning.
\newblock In Liakata, M.; Moreira, V.~P.; Zhang, J.; and Jurgens, D., eds.,
  \emph{Proceedings of the 64th Annual Meeting of the Association for
  Computational Linguistics (Volume 1: Long Papers)}, 12805--12825. San Diego,
  California, United States: Association for Computational Linguistics.
\newblock ISBN 979-8-89176-390-6.

\bibitem[{Zhou et~al.(2025)Zhou, Lin, Peng, Chen, Huang, Yang, and
  Yin}]{zhou2025mtil}
Zhou, Y.; Lin, Y.; Peng, F.; Chen, J.; Huang, K.; Yang, H.; and Yin, Z. 2025.
\newblock {MTIL}: Encoding Full History with Mamba for Temporal Imitation
  Learning.
\newblock \emph{IEEE Robotics and Automation Letters}.

\end{thebibliography}

\clearpage
\appendix

\section{Implementation Details}
\label{app:impl}

\noindent\textbf{Model architectures.}
The high-level policy $\pi_h$ uses Qwen3-VL-8B for RoboMemArena and RoboCerebra while 
Qwen3-VL-4B for RoboMME. The low-level policy $\pi_l$ is the default controller provided by
each benchmark: $\pi_{0.5}$ for RoboMemArena and RoboMME, OpenVLA-7B for RoboCerebra. Both
$\pi_l$ variants are frozen throughout training and evaluation. Memory indexing reuses the
Qwen3-VL components: visual descriptors come from the frozen vision tower, while text
descriptors come from the fixed SFT language backbone with RL adapters disabled. We mean-pool
non-padding text-token states, apply $\ell_2$ normalization, and cache each stored label
descriptor after its first computation.

\noindent\textbf{Memory bank hyperparameters.}
Semantic consolidation threshold $\tau{=}0.75$; visual near-duplicate threshold $\tau_v{=}0.90$;
temporal merge distance $d{=}6$ high-level steps; retrieval budget $k{=}10$ images; text--visual
fusion weight $\alpha{=}0.6$; capacity cap $K{=}50$ frames. These values are fixed across all
three benchmarks without per-task tuning.

\subsection{Memory-Bank Algorithms}
\label{app:memory-algorithms}

\noindent\textbf{Event-log representation.}
Each nominated write produces a record
$x=(x.\mathrm{image},x.t,x.z,x.e^{\text{txt}},x.e^{\text{vis}})$ in the event log
$\mathcal{E}=\{C_1,C_2,\ldots\}$. A semantic cluster $C$ stores the centroid
$C.\mu$ of its label embeddings, its latest write time $C.t_{\text{last}}$, and
an ordered occurrence list $C.\mathrm{occs}$. The flattened collection
$C.\mathrm{frames}$ is used for retrieval. An occurrence groups temporally
contiguous writes of the same semantic event, whereas a cluster can contain
multiple temporally separated occurrences.

\noindent\textbf{Online semantic consolidation.}
Algorithm~\ref{alg:consolidate} assigns a write to its nearest semantic cluster
when the label similarity clears $\tau$; otherwise it creates a new event type.
Within the selected cluster, a gap exceeding $d$ starts a new occurrence.
For a continuing occurrence, similarity above $\tau_v$ to the last stored visual
descriptor marks the write as a near duplicate, so no redundant frame is added.
The cluster centroid and latest-write time are updated for every nomination,
including a consolidated near duplicate. Thus, consolidation changes the
organization of policy-selected writes but does not independently nominate frames.

\begin{algorithm}[tb]
\caption{Online Semantic Consolidation (memory write)}
\label{alg:consolidate}
\textbf{Input}: nominated keyframe $x=(o,t,z,e^{\text{txt}},e^{\text{vis}})$; event log
$\mathcal{E}=\{C_1,\dots\}$\\
\textbf{Parameter}: semantic threshold $\tau$, visual near-duplicate threshold $\tau_v$, time distance $d$\\
\textbf{Output}: updated event log $\mathcal{E}$
\begin{algorithmic}[1]
\State $C^\ast \gets \arg\max_{C\in\mathcal{E}} \cos(e^{\text{txt}}, C.\mu)$ \quad(if $\mathcal{E}\neq\varnothing$)
\If{$\mathcal{E}=\varnothing$ {\bf or} $\cos(e^{\text{txt}}, C^\ast.\mu) < \tau$}
    \State $C^\ast \gets \textsc{NewCluster}(x)$ with $C^\ast.\mathrm{occs}=[\,[x]\,]$; $\mathcal{E} \gets \mathcal{E}\cup\{C^\ast\}$
\ElsIf{$t - C^\ast.t_{\text{last}} \le d$}
    \State append $x$ to the last occurrence unless $\cos(e^{\text{vis}}, e^{\text{vis}}_{\text{prev}}) > \tau_v$
\Else
    \State append $[x]$ to $C^\ast.\mathrm{occs}$
\EndIf
\State update $C^\ast.\mu$ with $e^{\text{txt}}$ and set $C^\ast.t_{\text{last}} \gets t$
\State \textbf{return} $\mathcal{E}$
\end{algorithmic}
\end{algorithm}

\noindent\textbf{Two-stage on-demand retrieval.}
Algorithm~\ref{alg:retrieve} forms its query only from information available
before the next subtask is predicted. Stage 1 selects event clusters by text
similarity to the task instruction and previous subtask. If none clears $\tau$,
the full event log is retained as a conservative fallback rather than returning
an empty memory context. Stage 2 ranks frames from the selected clusters using
the fused text--visual score and returns at most $k$ images. Semantic labels and
cached descriptors remain indexing metadata; only images and the identifiers
needed for release actions enter the VLM context.

\begin{algorithm}[tb]
\caption{Two-Stage On-Demand Retrieval (memory read)}
\label{alg:retrieve}
\textbf{Input}: task instruction $\ell$, previous subtask $\ell'_{t-1}$, current observation
$o_t$, event log $\mathcal{E}$\\
\textbf{Parameter}: semantic threshold $\tau$, budget $k$, fusion weight $\alpha$\\
\textbf{Output}: image set to place in the VLM context
\begin{algorithmic}[1]
\State $q^{\text{txt}} \gets \phi_{\text{txt}}(\ell \oplus \ell'_{t-1})$;\quad $q^{\text{vis}} \gets \phi_{\text{vis}}(o_t)$
\State $\mathcal{R} \gets \{\, C\in\mathcal{E} : \cos(q^{\text{txt}}, C.\mu) \ge \tau \,\}$ \Comment{stage 1: focus on relevant events}
\If{$\mathcal{R} = \varnothing$}
    \State $\mathcal{R} \gets \mathcal{E}$
\EndIf
\State $\mathcal{C} \gets \bigcup_{C\in\mathcal{R}} C.\text{frames}$
\State score$(x) \gets \alpha\cos(q^{\text{txt}}, x.e^{\text{txt}}) + (1{-}\alpha)\cos(q^{\text{vis}}, x.e^{\text{vis}})$
\State $\mathcal{S} \gets \textsc{Top-}k(\mathcal{C}, \text{score})$ \Comment{stage 2: rank candidates}
\State \textbf{return} $\{\, x.\text{image} : x\in\mathcal{S} \,\}$
\end{algorithmic}
\end{algorithm}

\noindent\textbf{Capacity and release.}
The retrieval budget $k$ bounds attended history, while the independent cap $K$
bounds stored history. After a write, automatic eviction restores the capacity
bound if necessary. The high-level policy may also release records proactively;
these learned actions can improve retrieval selectivity but are not required for
the hard storage bound.

\noindent\textbf{SFT warm-start.}
We fully fine-tune the language backbone on offline demonstration trajectories with
boundary-derived heuristic keyframe labels while keeping the vision tower frozen. This stage
does not execute online memory retrieval. Training uses 4$\times$A100 GPUs with DeepSpeed
ZeRO-3, per-device batch size 1, gradient accumulation 8 (effective batch 32), learning rate
$5{\times}10^{-6}$, warmup ratio $0.05$, bf16 precision, max sequence length 2048, and gradient
checkpointing. We train for 1 epoch (${\sim}$1000 steps, ${\sim}$8 hours).

\noindent\textbf{RL training.}
Starting from the SFT checkpoint, the RL stage runs PPO on subtask segments with GAE truncated at
segment boundaries. The complete objective uses recall scale $\beta{=}1.0$ and fixed per-frame
storage cost $c{=}0.01$ per high-level step, as selected by the sweeps in
Table~\ref{tab:abl-beta-c}. We adapt the language backbone through LoRA while keeping the vision
tower frozen, anchor the policy to the SFT reference with a KL penalty, and warm up the value head
on supervised rollouts before joint optimization.

\noindent\textbf{Delayed recall routing and PPO update.}
For each task rollout, we snapshot the current policy as $\pi_{\mathrm{old}}$ and keep it fixed
while collecting all linked subtask segments. Although each segment is a separate episode for
GAE, the memory bank and delayed-reward log persist across segment boundaries. For every
high-level transition, the rollout buffer stores
\[
\left(s_t^h,j(t),a_t^h,
\log\pi_{\mathrm{old}}(a_t^h\mid s_t^h),
V_{\mathrm{old}}(s_t^h,j(t)),
R_t^{\mathrm{seg}},|\mathcal M_t|\right).
\]
For every write, it additionally records the frame identifier $m$ and originating timestep
$t_m$. At each downstream segment $s$, we log $\mathrm{Ret}(s)$ and $Z_s$. No optimizer step is
taken between linked segments.

After the task rollout closes, each written frame receives the cumulative credit
\[
R^{\mathrm{recall}}(m)
=\sum_{s:m\in\mathrm{Ret}(s)}
\frac{\beta Z_s}{|\mathrm{Ret}(s)|}.
\]
Frames never retrieved, or retrieved only in unsuccessful segments, receive zero recall credit.
Each cumulative credit is inserted exactly once at its originating timestep:
\[
\widetilde R_t^h
=R_t^{\mathrm{seg}}-c|\mathcal M_t|
+\sum_{m:t_m=t}R^{\mathrm{recall}}(m).
\]
If multiple frames are written at the same timestep, their credits are summed.

We then recompute returns and GAE separately for each segment using $\widetilde R_t^h$. Segment
boundaries remain terminal, so neither value bootstrapping nor eligibility traces cross into the
next segment; the cross-segment dependency enters only through the credit routed to the earlier
reward. For $t$ in segment $j(t)$, the corrected temporal-difference residual and GAE are
\[
\widetilde\delta_t
=\widetilde R_t^h
+\gamma V_{\mathrm{old}}(s_{t+1}^h,j(t))
-V_{\mathrm{old}}(s_t^h,j(t)),
\]
\[
\widetilde A_t
=\sum_{l=0}^{T_{j(t)}-t-1}
(\gamma\lambda)^l\widetilde\delta_{t+l},
\]
where the bootstrap value is zero at the segment terminal timestep $T_{j(t)}$. The corrected
value target is
\[
\widetilde G_t
=\sum_{l=0}^{T_{j(t)}-t-1}\gamma^l\widetilde R_{t+l}^h,
\]
and the value loss is
\[
\mathcal L_V
=\frac{1}{|\mathcal B|}\sum_{t\in\mathcal B}
\left(V_\phi(s_t^h,j(t))-\operatorname{sg}[\widetilde G_t]\right)^2.
\]
The segment index is available at collection time and provides progress information without
revealing downstream outcomes. The stored log-probability gives the standard PPO ratio
\[
\rho_t(\theta)
=\exp\!\left(
\log\pi_\theta(a_t^h\mid s_t^h)
-\log\pi_{\mathrm{old}}(a_t^h\mid s_t^h)
\right).
\]
Multiple PPO epochs reuse the same old-policy log-probabilities. After optimization, both buffers
are cleared and the updated policy becomes the rollout policy for the next task. The complete
loss is
\[
\mathcal L
=\mathcal L_{\mathrm{policy}}^{\mathrm{PPO}}
+\lambda_V\mathcal L_V-\lambda_H\mathcal H(\pi_\theta)
+\lambda_{\mathrm{KL}}D_{\mathrm{KL}}(\pi_\theta\Vert\pi_{\mathrm{SFT}}).
\]

\noindent\textbf{Inference.}
We follow the evaluation protocol of each benchmark and adapt our inference accordingly.
All benchmarks share the same memory bank hyperparameters ($\tau$, $\tau_v$, $d$, $k$, $\alpha$,
$K$) and the same retrieval procedure (Algorithm~\ref{alg:retrieve}); only the control timing and
episode structure differ. In particular, $k{=}10$ bounds the number of retrieved historical
keyframes in the VLM context, while $K{=}50$ bounds the stored bank. In RoboMME and
RoboMemArena, each keyframe contains synchronized \texttt{agentview\_rgb} and
\texttt{eye\_in\_hand\_rgb} views. Together with the five-timestep recent window, the
retrieval budget limits each high-level decision to at most $2k+2\times5=30$ visual
inputs, independently of trajectory length.

\vspace{\baselineskip}

\textit{RoboMME.}
The low-level policy $\pi_l$ ($\pi_{0.5}$) uses an action chunk size of 20 and executes the
first 16 steps per chunk. The high-level VLM $\pi_h$ is called asynchronously every 16
environment steps (aligned with each chunk boundary), consuming 5 recent timesteps plus up to
$k{=}10$ retrieved keyframes, and generates up to 512 tokens (subtask +
write/release decisions). Each episode has a maximum horizon of 1{,}300 steps. We evaluate 50 episodes per
task (800 episodes per run across 16 tasks) and average over the last three checkpoints for each
of four random seeds (12 runs).

\textit{RoboMemArena.}
The system runs asynchronously. The high-level VLM (S2) updates at approximately
1.06\,Hz, corresponding to an interval of about 0.94\,s between updates. The
low-level VLA (S1, $\pi_{0.5}$) runs at approximately 3.40\,Hz. S2 consumes a recent sliding window of 5 timesteps
plus up to $k{=}10$ keyframes retrieved from the capacity-bounded event log ($K{=}50$). It
predicts the current subtask, an optional keyframe write with its semantic label, and optional
release operations. The average trajectory length is ${\sim}$1{,}076 steps. For each method, we
evaluate 10 rollouts for each of the 26 tasks under four random seeds (260 episodes per seed;
1{,}040 episodes total per variant) and report the mean and standard deviation of Task Success
Rate (TSR) and Cumulative Success Rate (CSR). The same rollout count is used for every variant in
Table~\ref{tab:robomemarena}.

\textit{RoboCerebra.}
The low-level policy $\pi_l$ (OpenVLA-7B, frozen) executes discrete actions at 256$\times$256
input resolution. The high-level VLM processes low-frequency egocentric observations and updates
step-level subgoals stored in the memory bank. The average trajectory length is ${\sim}$2{,}972
steps. We evaluate 600 rollouts (60 tasks $\times$ 10 trials) and report task success, planning
accuracy, planning efficiency, and action completion accuracy.

\subsection{Prompt Template}
\label{app:prompts}

Listing~\ref{lst:memory-prompt} specifies the prompt used by the high-level memory manager.
Images are inserted separately at the two placeholders shown in the template: retrieved memory
precedes the recent visual context. The write position indexes a recent \emph{timestep} in
$\{1,\ldots,10\}$.

\begin{listing*}[!t]
\begin{lstlisting}[numbers=none, basicstyle=\ttfamily,
breaklines=true, columns=fullflexible]
SYSTEM
You are a high-level robotic planner with an episodic memory system.
At each step you are given up to ten retrieved memory keyframes followed
by five recent timesteps.

Return the following structured output:
<write position="N">one-line semantic label</write>  (optional)
<release id="KF_ID"/>                                 (zero or more)
<subtask>instruction for the low-level policy</subtask> (required)

The write position N is a timestep index in the recent context (1--10).
The memory system retrieves at most ten relevant keyframes and enforces
capacity automatically; release operations are optional and proactive.

USER
Task instruction: {task_instruction}
Step {step}.
Retrieved memory:
<retrieved_keyframe_images>
[KF_ID step=t]
Recent visual context (five timesteps):
<recent_observation_images>
Previous subtask: {prev_subtask}
Predict the next subtask and optional memory operations.
\end{lstlisting}
\caption{System prompt and user template for the high-level memory manager.}
\label{lst:memory-prompt}
\end{listing*}

\section{RoboMME Detailed Results}
\label{app:robomme-per-task}

Table~\ref{tab:robomme-per-task} resolves the suite averages into individual tasks; perceptual
baselines are reported under the same memory-as-context integration as \method{} for a
like-for-like comparison. RL improves both interfaces on most counting, permanence, and reference
tasks; the strongest gains occur with GroundedSG, where remembered evidence can later be spatially
grounded. Under matched context integration the learned manager is the best method on
the large majority of tasks, including the imitation tasks Route and PatternLock; the
context-integrated perceptual baselines lead only where dense visual history helps directly, such
as SwingXtimes.

\begin{table*}[!t]
\centering
\setlength{\tabcolsep}{3.5pt}
\renewcommand{\arraystretch}{1.05}
\resizebox{\textwidth}{!}{%
\begin{tabular}{ll cccccccc}
\toprule
\multicolumn{2}{l}{\textbf{Method}} & \multicolumn{4}{c}{\textbf{Counting}} & \multicolumn{4}{c}{\textbf{Permanence}} \\
\cmidrule(lr){3-6}\cmidrule(lr){7-10}
& & \textbf{BinFill} & \textbf{PickXtimes} & \textbf{SwingXtimes} & \textbf{StopCube} & \textbf{VideoUmsk} & \textbf{ButtonUmsk} & \textbf{VideoUmskS} & \textbf{ButtonUmskS} \\
\midrule
\multirow{5}{*}{\emph{SimpleSG}} & Gemini & $46.00 \pm 7.14$ & $63.00 \pm 7.07$ & $45.00 \pm 4.24$ & $2.00 \pm 0.00$ & $29.00 \pm 1.41$ & $9.00 \pm 7.07$ & $14.00 \pm 2.83$ & $2.00 \pm 2.83$ \\
& QwenVL & $\underline{77.56} \pm 2.19$ & $95.33 \pm 2.00$ & $5.11 \pm 1.45$ & $0.44 \pm 0.88$ & $\underline{34.22} \pm 3.53$ & $19.33 \pm 8.31$ & $15.33 \pm 2.83$ & $9.56 \pm 4.56$ \\
& \method{} & $71.00 \pm 5.67$ & $95.00 \pm 1.91$ & $\underline{81.00} \pm 9.63$ & $10.00 \pm 8.68$ & $24.00 \pm 2.67$ & $20.00 \pm 1.15$ & $\underline{16.00} \pm 2.11$ & $5.00 \pm 2.69$ \\
& \method{} + RL$_{\text{Seg}}$ & $77.00 \pm 8.75$ & $\underline{98.00} \pm 1.94$ & $\boldsymbol{100.00} \pm \mathord{\hphantom{0}0.00}$ & $\underline{15.00} \pm 13.15$ & $28.00 \pm 5.50$ & $\underline{21.00} \pm 1.15$ & $\boldsymbol{20.00} \pm 2.54$ & $\underline{10.00} \pm 4.81$ \\
& \method{} + RL$_{\text{Seg+Mem}}$ & $\boldsymbol{82.00} \pm 7.04$ & $\boldsymbol{100.00} \pm 0.00$ & $\boldsymbol{100.00} \pm 0.00$ & $\boldsymbol{22.00} \pm 15.89$ & $\boldsymbol{38.00} \pm 6.28$ & $\boldsymbol{22.00} \pm 1.15$ & $\boldsymbol{20.00} \pm 2.45$ & $\boldsymbol{14.00} \pm 3.23$ \\
\midrule
\multirow{6}{*}{\emph{GroundedSG}} & Gemini & $26.00 \pm 8.49$ & $18.00 \pm 0.00$ & $4.00 \pm 0.00$ & $3.00 \pm 1.41$ & $36.00 \pm 0.00$ & $14.00 \pm 2.83$ & $13.00 \pm 1.41$ & $0.00 \pm 0.00$ \\
& QwenVL & $52.00 \pm 2.00$ & $\underline{92.67} \pm 3.06$ & $7.33 \pm 6.11$ & $0.00 \pm 0.00$ & $\underline{88.67} \pm 1.15$ & $24.00 \pm 2.00$ & $30.67 \pm 1.15$ & $14.00 \pm 2.00$ \\
& MemER & $56.67 \pm 3.06$ & $79.33 \pm 4.16$ & $59.33 \pm 8.33$ & $0.00 \pm 0.00$ & $81.33 \pm 3.06$ & $72.00 \pm 3.46$ & $38.00 \pm 0.00$ & $21.33 \pm 3.06$ \\
& \method{} & $81.00 \pm 1.15$ & $\boldsymbol{100.00} \pm 0.00$ & $78.00 \pm 0.94$ & $15.00 \pm 9.10$ & $98.00 \pm 0.00$ & $\underline{94.00} \pm 2.00$ & $45.00 \pm 0.33$ & $27.00 \pm 5.97$ \\
& \method{} + RL$_{\text{Seg}}$ & $\underline{83.00} \pm 3.46$ & $\boldsymbol{100.00} \pm 0.00$ & $80.00 \pm 1.33$ & $\underline{21.00} \pm 11.22$ & $\underline{99.00} \pm 1.00$ & $\underline{95.00} \pm 1.92$ & $\underline{48.00} \pm 0.47$ & $\underline{28.00} \pm 5.58$ \\
& \method{} + RL$_{\text{Seg+Mem}}$ & $\boldsymbol{88.00} \pm 3.62$ & $\boldsymbol{100.00} \pm 0.00$ & $\underline{84.00} \pm 0.94$ & $\boldsymbol{28.00} \pm 6.09$ & $\boldsymbol{100.00} \pm 0.00$ & $\boldsymbol{96.00} \pm 1.15$ & $\boldsymbol{52.00} \pm 0.67$ & $\boldsymbol{30.00} \pm 2.26$ \\
\hdashline
\multirow{3}{*}{\emph{Perceptual}} & SAM2Act+ & $40.00 \pm 5.29$ & $76.00 \pm 2.00$ & $25.33 \pm 1.15$ & $0.00 \pm 0.00$ & $27.33 \pm 1.15$ & $32.00 \pm 0.00$ & $18.00 \pm 5.29$ & $26.67 \pm 1.15$ \\
& TokenDrop+Context & $48.67 \pm 4.58$ & $85.11 \pm 4.14$ & $\textbf{94.67} \pm 3.00$ & $3.11 \pm 3.89$ & $33.78 \pm 5.33$ & $31.56 \pm 3.43$ & $26.22 \pm 2.11$ & $16.00 \pm 5.92$ \\
& FrameSamp+Context & $41.22 \pm 4.27$ & $72.00 \pm 3.74$ & $73.67 \pm 11.08$ & $13.67 \pm 8.82$ & $26.89 \pm 5.28$ & $30.22 \pm 3.52$ & $20.89 \pm 2.94$ & $15.22 \pm 3.93$ \\
\bottomrule
\end{tabular}%
}

\vspace{4pt}

\resizebox{\textwidth}{!}{%
\begin{tabular}{ll cccccccc}
\toprule
\multicolumn{2}{l}{\textbf{Method}} & \multicolumn{4}{c}{\textbf{Reference}} & \multicolumn{4}{c}{\textbf{Imitation}} \\
\cmidrule(lr){3-6}\cmidrule(lr){7-10}
& & \textbf{PickHighL} & \textbf{VideoRepick} & \textbf{VideoPlcBtn} & \textbf{VideoPlcOrd} & \textbf{MoveCube} & \textbf{InsertPeg} & \textbf{PatternLock} & \textbf{Route} \\
\midrule
\multirow{5}{*}{\emph{SimpleSG}} & Gemini & $20.00 \pm 2.83$ & $15.00 \pm 1.41$ & $26.00 \pm 8.49$ & $\textbf{29.00} \pm 7.07$ & $61.00 \pm 1.41$ & $\underline{4.00} \pm 0.00$ & $7.00 \pm 1.41$ & $0.00 \pm 0.00$ \\
& QwenVL & $17.11 \pm 3.18$ & $\underline{25.33} \pm 3.74$ & $\textbf{33.33} \pm 3.46$ & $25.11 \pm 4.81$ & $82.00 \pm 6.78$ & $3.78 \pm 1.56$ & $12.67 \pm 2.00$ & $7.78 \pm 3.07$ \\
& \method{} & $40.00 \pm 4.00$ & $24.00 \pm 1.09$ & $26.00 \pm 2.98$ & $21.00 \pm 1.11$ & $82.00 \pm 4.71$ & $\underline{4.00} \pm 0.94$ & $\underline{18.00} \pm 0.82$ & $16.00 \pm 0.47$ \\
& \method{} + RL$_{\text{Seg}}$ & $\underline{42.00} \pm 3.92$ & $25.00 \pm 4.04$ & $30.00 \pm 3.92$ & $23.00 \pm 2.69$ & $\underline{88.00} \pm 5.23$ & $\boldsymbol{6.00} \pm 1.41$ & $\underline{18.00} \pm 0.67$ & $\underline{18.00} \pm 0.82$ \\
& \method{} + RL$_{\text{Seg+Mem}}$ & $\boldsymbol{44.00} \pm 2.36$ & $\boldsymbol{26.00} \pm 4.19$ & $\underline{32.00} \pm 3.33$ & $\underline{26.00} \pm 2.98$ & $\boldsymbol{92.00} \pm 3.08$ & $\boldsymbol{6.00} \pm 1.25$ & $\boldsymbol{22.00} \pm 0.54$ & $\boldsymbol{20.00} \pm 0.67$ \\
\midrule
\multirow{6}{*}{\emph{GroundedSG}} & Gemini & $9.00 \pm 4.24$ & $17.00 \pm 1.41$ & $12.00 \pm 5.66$ & $7.00 \pm 1.41$ & $17.00 \pm 4.24$ & $0.00 \pm 0.00$ & $7.00 \pm 4.24$ & $2.00 \pm 0.00$ \\
& QwenVL & $15.11 \pm 1.15$ & $25.33 \pm 1.15$ & $54.00 \pm 4.00$ & $31.78 \pm 1.15$ & $71.56 \pm 1.15$ & $3.33 \pm 1.15$ & $6.67 \pm 2.31$ & $6.00 \pm 2.00$ \\
& MemER & $\textbf{70.67} \pm 4.16$ & $25.33 \pm 6.11$ & $30.00 \pm 3.46$ & $26.00 \pm 2.00$ & $82.67 \pm 3.06$ & $6.67 \pm 1.15$ & $16.67 \pm 1.15$ & $12.00 \pm 3.46$ \\
& \method{} & $54.00 \pm 2.26$ & $36.00 \pm 0.47$ & $65.00 \pm 0.33$ & $38.00 \pm 0.00$ & $80.00 \pm 3.81$ & $\underline{10.00} \pm 1.83$ & $22.00 \pm 0.47$ & $18.00 \pm 1.70$ \\
& \method{} + RL$_{\text{Seg}}$ & $58.00 \pm 3.89$ & $\underline{40.00} \pm 0.47$ & $\underline{68.00} \pm 0.00$ & $\underline{41.00} \pm 0.33$ & $\underline{87.00} \pm 5.22$ & $\underline{10.00} \pm 2.05$ & $\underline{26.00} \pm 0.67$ & $\underline{20.00} \pm 2.49$ \\
& \method{} + RL$_{\text{Seg+Mem}}$ & $\underline{62.00} \pm 4.27$ & $\boldsymbol{48.00} \pm 0.00$ & $\boldsymbol{72.00} \pm 0.00$ & $\boldsymbol{44.00} \pm 0.47$ & $\boldsymbol{92.00} \pm 4.18$ & $\boldsymbol{12.00} \pm 1.89$ & $\boldsymbol{28.00} \pm 0.67$ & $\boldsymbol{24.00} \pm 2.05$ \\
\hdashline
\multirow{3}{*}{\emph{Perceptual}} & SAM2Act+ & $17.33 \pm 2.31$ & $5.33 \pm 2.31$ & $24.67 \pm 4.16$ & $20.00 \pm 2.00$ & $29.33 \pm 2.31$ & $0.00 \pm 0.00$ & $0.00 \pm 0.00$ & $0.00 \pm 0.00$ \\
& TokenDrop+Context & $20.67 \pm 4.24$ & $17.78 \pm 2.11$ & $31.11 \pm 3.48$ & $25.33 \pm 5.20$ & $81.33 \pm 4.12$ & $4.00 \pm 3.32$ & $12.67 \pm 4.00$ & $\underline{20.00} \pm 3.16$ \\
& FrameSamp+Context & $17.67 \pm 2.83$ & $15.22 \pm 4.08$ & $30.00 \pm 4.68$ & $20.89 \pm 6.28$ & $77.22 \pm 7.87$ & $1.22 \pm 1.63$ & $15.22 \pm 2.34$ & $19.67 \pm 3.67$ \\
\bottomrule
\end{tabular}%
}
\caption{\textbf{RoboMME per-task success rates (\%).} Results report mean success rates and
standard deviations.
Rows follow the evaluation settings in
Table~\ref{tab:robomme}; task columns are grouped by suite. Bold and underline mark the best and
second-best results, respectively: SimpleSG is ranked separately, whereas GroundedSG and
perceptual memory are ranked jointly.}
\label{tab:robomme-per-task}
\end{table*}

\section{RoboCerebra Generalization Results}
\label{app:robocerebra-results}

RoboCerebra serves as a supplementary transfer evaluation: it changes both the benchmark
distribution and the frozen low-level controller relative to RoboMemArena. As shown in
Table~\ref{tab:robocerebra}, the complete memory manager improves average success over the
published Hierarchical Framework and over its SFT initialization. Gains under observation
mismatch and memory exploration are consistent with retrieved keyframes helping the planner
condition later subtasks on realized execution history.

\begin{table*}[!t]
\centering
\scalebox{0.85}{%
\begin{tabular}{l ccccccc}
\toprule
\multirow{2}{*}{\textbf{Planner}} &
\textbf{Random} & \textbf{Observation} & \textbf{Memory} & \textbf{Memory} &
\multirow{2}{*}{\textbf{Mix}} & \multirow{2}{*}{\textbf{Ideal}} &
\multirow{2}{*}{\textbf{Average}} \\
& \textbf{Disturbance} & \textbf{Mismatch} & \textbf{Exploration} &
\textbf{Execution} & & & \\
\midrule
GPT-4o & 18.63 & 19.45 & 8.04 & 16.69 & 11.48 & 21.92 & 16.04 \\
Hier.\ Framework & 18.63 & \underline{19.18} & 9.06 & \underline{17.83} & 13.21 & 21.10 & 16.55 \\
\midrule
\method{} & $20.00 \pm 0.00$ & $18.33 \pm 2.04$ & $26.67 \pm 2.72$ & $17.33 \pm 3.36$ & $21.67 \pm 2.04$ & $20.00 \pm 0.00$ & $20.67 \pm 1.67$ \\
\method{} + RL$_{\text{Seg}}$ & $\underline{21.68} \pm 3.09$ & $\underline{21.66} \pm 5.15$ & $\boldsymbol{33.32} \pm 8.50$ & $12.51 \pm 2.32$ & $\underline{23.34} \pm 7.35$ & $\underline{22.50} \pm 4.12$ & $\underline{22.50} \pm 5.09$ \\
\method{} + RL$_{\text{Seg+Mem}}$ & $\boldsymbol{23.33} \pm 4.78$ & $\boldsymbol{25.00} \pm 4.63$ & $\underline{32.57} \pm 3.15$ & $\boldsymbol{21.67} \pm 3.79$ & $\boldsymbol{25.00} \pm 4.63$ & $\boldsymbol{25.00} \pm 4.63$ & $\boldsymbol{25.43} \pm 4.33$ \\
\bottomrule
\end{tabular}
}
\caption{\textbf{RoboCerebra generalization results.} Success rates (\%) are
reported for all six settings and their average. Our results are mean$\pm$SD; published
baselines are point estimates. Bold and underline indicate the best and second-best results.}
\label{tab:robocerebra}
\end{table*}

\section{Ablation Studies}
\label{app:ablations}

\subsection{Text-Summary Ablation}
\label{app:text-summary}

RAEM uses images as its primary memory evidence and short semantic labels only to organize and
retrieve them. We locally ablate this design by additionally placing each retrieved frame's
subtask summary in the VLM context. Table~\ref{tab:abl-text-summary} shows that this variant
reaches 55.6 CSR and 37.3 TSR, compared with 56.6 CSR and 39.6 TSR for RAEM. Although summaries
slightly improve Occlusion CSR (27.2 versus 26.4), they reduce performance on the other three
categories, most notably Counting (75.8 versus 79.5 CSR). Thus, longer textual summaries provide
no consistent benefit beyond the retrieved visual evidence and its short index labels. This is
consistent with MemER's finding that adding predicted subtask text to visual memory does not
improve aggregate performance~\citep{sridhar2025memer}.

\begin{table*}[!t]
\centering
\setlength{\tabcolsep}{2pt}
\scalebox{0.85}{
\begin{tabular}{l cc cc cc cc cc}
\toprule
& \multicolumn{2}{c}{\textbf{Transferring}} & \multicolumn{2}{c}{\textbf{Occlusion}} &
\multicolumn{2}{c}{\textbf{Counting}} & \multicolumn{2}{c}{\textbf{Sequence}} &
\multicolumn{2}{c}{\textbf{Avg.}} \\
\cmidrule(lr){2-3}\cmidrule(lr){4-5}\cmidrule(lr){6-7}\cmidrule(lr){8-9}\cmidrule(lr){10-11}
\textbf{Method} & TSR & CSR & TSR & CSR & TSR & CSR & TSR & CSR & TSR & CSR \\
\midrule
\method{} & $53.8 \pm 9.8$ & $65.6 \pm 5.7$ & $15.0 \pm 4.15$ & $26.4 \pm 2.15$ &
$48.6 \pm 5.6$ & $79.5 \pm 2.75$ & $77.5 \pm 4.95$ & $90.5 \pm 4.35$ &
$39.6 \pm 2.5$ & $56.6 \pm 1.4$ \\
\method{}+text-summary & $48.8 \pm 6.9$ & $65.0 \pm 4.4$ & $18.6 \pm 4.35$ & $27.2 \pm 2.5$ &
$41.4 \pm 3.7$ & $75.8 \pm 2.65$ & $70.0 \pm 4.95$ & $89.2 \pm 4.4$ &
$37.3 \pm 2.3$ & $55.6 \pm 1.35$ \\
\bottomrule
\end{tabular}}
\caption{\textbf{Text-summary ablation on RoboMemArena.} TSR and CSR (\%) are reported as
mean $\pm$ standard deviation over four random seeds. Both variants use the same SFT high-level
VLM and memory configuration; the second additionally supplies retrieved frames' subtask
summaries to the VLM.}
\label{tab:abl-text-summary}
\end{table*}

\subsection{Hyperparameter Sensitivity}
\label{app:hyperparameter-ablations}

All hyperparameter ablations in this section are conducted on RoboMemArena by sweeping one
parameter at a time, holding all others at default, and reporting CSR / TSR. These defaults are
shared across all three benchmarks without per-task tuning. The bank-level sweeps of $k$, $K$,
$\tau$, and $\alpha$ use the SFT checkpoint of \method{}, whose default point is
$56.6$ CSR / $39.6$ TSR. The reward sweeps of $\beta$ and $c$ and the write-time consolidation
sweeps of $d$ and $\tau_v$ use the complete \method{} + RL$_{\text{Seg+Mem}}$ model, whose default
point is $63.1$ CSR / $50.0$ TSR. RoboMemArena is chosen because it is the fastest to evaluate and
its four categories exercise all memory demands. Two sweeps are also direct mechanism ablations:
$\beta{=}0$ disables the hindsight recall reward entirely, and $K{=}\infty$ removes the capacity
bound.

\noindent\textbf{Retrieval and capacity ($k$, $K$).}
Table~\ref{tab:abl-kK} varies the retrieval budget $k$ and the capacity cap $K$. We expect
performance to rise with $k$ up to a point and then plateau or degrade as irrelevant frames
enter the context, and to be insensitive to $K$ once it exceeds the number of genuinely useful
keyframes, so that the bounded bank matches the unbounded one.

\begin{table}[!t]
\centering
\small
\setlength{\tabcolsep}{5pt}
\begin{tabular}{l c c | l c c}
\toprule
$k$ & CSR & TSR & $K$ & CSR & TSR \\
\midrule
3           & 51.8 & 32.3 & 20            & 53.9 & 35.4 \\
5           & 54.2 & 35.8 & 35            & 56.1 & 39.0 \\
\textbf{10} & 56.6 & 39.6 & \textbf{50}   & 56.6 & 39.6 \\
15          & 56.9 & 40.0 & 75            & 56.4 & 39.3 \\
20          & 56.7 & 39.8 & $\infty$      & 55.7 & 38.7 \\
\bottomrule
\end{tabular}
\caption{\textbf{Retrieval budget $k$ and capacity cap $K$.} Results use
\method{}, with all other hyperparameters at default. Default setting ($k{=}10$, $K{=}50$)
in \textbf{bold}.}
\label{tab:abl-kK}
\end{table}

The retrieval sweep shows that performance improves sharply from $k{=}3$ to $k{=}10$
($+4.8$ CSR and $+7.3$ TSR), after which the gains are small: $k{=}15$ reaches the
best point estimate (56.9 CSR / 40.0 TSR), while $k{=}20$ is essentially unchanged.
We therefore use $k{=}10$ as the lower-budget point on this plateau. Capacity exhibits a
similar trade-off. Reducing the bank to $K{=}20$ lowers performance to 53.9 CSR / 35.4 TSR,
whereas increasing the cap beyond 50 provides no improvement; the unbounded bank reaches
55.7 CSR / 38.7 TSR. Thus, $K{=}50$ retains sufficient evidence without relying on
unbounded accumulation.

\noindent\textbf{Consolidation and retrieval index ($\tau$, $\alpha$).}
Table~\ref{tab:abl-tau-alpha} varies the semantic threshold $\tau$ and the text--visual fusion
weight $\alpha$. The endpoints of $\alpha$ isolate the two halves of our hybrid index:
$\alpha{=}0$ retrieves by image similarity alone and $\alpha{=}1$ by label similarity alone,
quantifying the value of combining them.

\begin{table}[!t]
\centering
\small
\setlength{\tabcolsep}{5pt}
\begin{tabular}{l c c | l c c}
\toprule
$\tau$ & CSR & TSR & $\alpha$ & CSR & TSR \\
\midrule
0.60          & 54.0 & 35.5 & 0.0 & 52.6 & 34.0 \\
0.70          & 55.8 & 38.1 & 0.3               & 55.5 & 38.0 \\
\textbf{0.75} & 56.6 & 39.6 & \textbf{0.6}      & 56.6 & 39.6 \\
0.85          & 55.2 & 37.6 & 0.8               & 55.8 & 38.7 \\
0.90          & 53.3 & 34.4 & 1.0  & 53.8 & 35.6 \\
\bottomrule
\end{tabular}
\caption{\textbf{Semantic threshold $\tau$ and fusion weight $\alpha$.} Results
use \method{}, with all other hyperparameters at default. Default setting
($\tau{=}0.75$, $\alpha{=}0.6$) in \textbf{bold}.}
\label{tab:abl-tau-alpha}
\end{table}

Both sweeps favor an intermediate setting. The semantic threshold peaks at
$\tau{=}0.75$ (56.6 CSR / 39.6 TSR); lower thresholds admit broader but less selective
candidate sets, while higher thresholds reduce the available recall set. Likewise, the hybrid
index at $\alpha{=}0.6$ exceeds either endpoint: visual-only ranking reaches 52.6 CSR / 34.0
TSR and label-only ranking reaches 53.8 CSR / 35.6 TSR. This is consistent with text providing
semantic candidate organization while visual similarity distinguishes the most relevant
state evidence within that organization.

\noindent\textbf{Reward shaping ($\beta$, $c$).}
Table~\ref{tab:abl-beta-c} varies the recall-reward scale $\beta$ and the per-frame storage cost
$c$. The $\beta{=}0$ row measures the contribution of hindsight credit assignment in isolation:
without it, write and release decisions are driven only by the completion reward and the cost
penalty. The $c{=}0$ row removes selective-retention pressure, under which we expect the bank to
fill toward $K$ and retrieval precision to fall.

\begin{table}[!t]
\centering
\small
\setlength{\tabcolsep}{5pt}
\begin{tabular}{l c c | l c c}
\toprule
$\beta$ & CSR & TSR & $c$ & CSR & TSR \\
\midrule
0.0 & 55.8 & 37.0 & 0.0            & 58.3 & 42.2 \\
0.5                & 61.2 & 46.0 & 0.005          & 61.9 & 47.6 \\
\textbf{1.0}       & 63.1 & 50.0 & \textbf{0.01}  & 63.1 & 50.0 \\
2.0                & 61.9 & 47.7 & 0.02           & 61.0 & 46.3 \\
--                 & -- & -- & 0.05           & 56.7 & 38.8 \\
\bottomrule
\end{tabular}
\caption{\textbf{Recall scale $\beta$ and storage cost $c$.} Results use
\method{} + RL$_{\text{Seg+Mem}}$, with all other hyperparameters at default. Default setting
($\beta{=}1.0$, $c{=}0.01$) in \textbf{bold}; $\beta{=}0$ disables hindsight credit assignment.}
\label{tab:abl-beta-c}
\end{table}

The reward sweeps show that both hindsight credit and retention pressure are necessary.
Removing recall credit ($\beta{=}0$) reduces performance from 63.1 CSR / 50.0 TSR to
55.8 CSR / 37.0 TSR, while scaling the credit below or above $\beta{=}1.0$ also lowers both
metrics. The storage-cost sweep follows the same pattern: without a cost, performance is
58.3 CSR / 42.2 TSR, and excessive cost ($c{=}0.05$) reduces it to 56.7 CSR / 38.8 TSR.
The default $c{=}0.01$ therefore balances retaining evidence for later use against suppressing
low-utility frames, in line with the holding-cost objective in Equation~\ref{eq:high-level-reward}.

\noindent\textbf{Consolidation distances ($d$, $\tau_v$).}
For completeness, Table~\ref{tab:abl-d-tauv} varies the temporal merge distance $d$ and the
visual near-duplicate threshold $\tau_v$; both control only near-duplicate merging at write time
and are expected to have a minor effect over reasonable ranges.

\begin{table}[!t]
\centering
\small
\setlength{\tabcolsep}{5pt}
\begin{tabular}{l c c | l c c}
\toprule
$d$ & CSR & TSR & $\tau_v$ & CSR & TSR \\
\midrule
3          & 61.8 & 47.5 & 0.85          & 60.8 & 46.0 \\
\textbf{6} & 63.1 & 50.0 & \textbf{0.90} & 63.1 & 50.0 \\
10         & 60.7 & 45.8 & 0.95          & 61.5 & 47.4 \\
\bottomrule
\end{tabular}
\caption{\textbf{Temporal merge distance $d$ and visual threshold $\tau_v$.}
Results use \method{} + RL$_{\text{Seg+Mem}}$, with all other hyperparameters at default. Default
setting ($d{=}6$, $\tau_v{=}0.90$) in \textbf{bold}.}
\label{tab:abl-d-tauv}
\end{table}

The write-time consolidation parameters are less sensitive over the tested ranges, but both
still favor the default. Setting $d{=}6$ gives 63.1 CSR / 50.0 TSR, compared with
61.8 / 47.5 at $d{=}3$ and 60.7 / 45.8 at $d{=}10$. Similarly, $\tau_v{=}0.90$ gives
63.1 / 50.0, whereas more aggressive merging at 0.85 and retaining more near-duplicate
frames at 0.95 both reduce performance. These results are consistent with moderate consolidation
preserving distinct state changes while avoiding redundant entries in the retrieval pool.

\section{Qualitative Memory Lifecycle}
\label{app:memory-lifecycle}

\begin{figure*}[!t]
\centering
\small
\begin{minipage}{.98\textwidth}
\centering
\textbf{Memory events in an illustrative Task 26 rollout}\\[-1pt]
\scriptsize
\colorbox{blue!10}{\strut WRITE \texttt{KF0} $t{=}65$}
$\rightarrow$
\colorbox{blue!10}{\strut WRITE \texttt{KF1} $t{=}95$}
$\rightarrow$
\colorbox{blue!10}{\strut WRITE \texttt{KF2} $t{=}125$}
$\rightarrow$
\colorbox{blue!10}{\strut WRITE \texttt{KF3} $t{=}150$}
$\rightarrow$
\colorbox{red!12}{\strut RELEASE \texttt{KF1} $t{=}185$}
$\rightarrow$
\colorbox{blue!10}{\strut WRITE \texttt{KF4} $t{=}215$}\\[-1pt]
\colorbox{blue!10}{\strut WRITE \texttt{KF5} $t{=}250$}
$\rightarrow$
\colorbox{blue!10}{\strut WRITE \texttt{KF6} $t{=}315$}
$\rightarrow$
\colorbox{blue!10}{\strut WRITE \texttt{KF7} $t{=}350$}
$\rightarrow$
\colorbox{blue!10}{\strut WRITE \texttt{KF8} $t{=}450$}
$\rightarrow$
\colorbox{orange!14}{\strut RETRIEVE $\{\texttt{KF0,KF2,KF6,KF7,KF8}\}$ at $t{=}485$ ($k{=}5$)}
\end{minipage}
\vspace{3pt}
\setlength{\tabcolsep}{3pt}
\begin{tabular}{c@{\hspace{7pt}}c@{\hspace{7pt}}c@{\hspace{7pt}}c@{\hspace{7pt}}c}
\multicolumn{5}{c}{\textbf{Keyframes retrieved at $t{=}485$}} \\
\includegraphics[width=.155\textwidth]{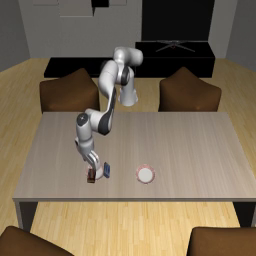} &
\includegraphics[width=.155\textwidth]{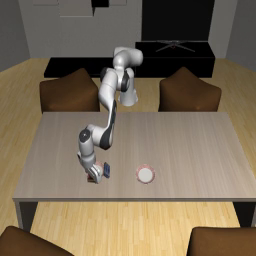} &
\includegraphics[width=.155\textwidth]{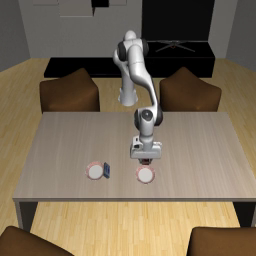} &
\includegraphics[width=.155\textwidth]{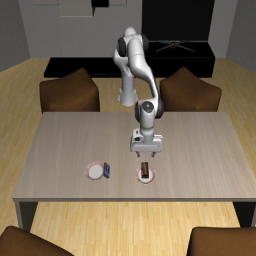} &
\includegraphics[width=.155\textwidth]{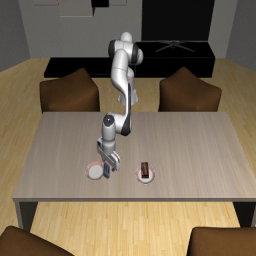} \\
\scriptsize \texttt{KF0}, written $t{=}65$ &
\scriptsize \texttt{KF2}, written $t{=}125$ &
\scriptsize \texttt{KF6}, written $t{=}315$ &
\scriptsize \texttt{KF7}, written $t{=}350$ &
\scriptsize \texttt{KF8}, written $t{=}450$ \\
\scriptsize \emph{pick up chocolate pudding} &
\scriptsize \emph{pick up chocolate pudding} &
\scriptsize \emph{place chocolate pudding} &
\scriptsize \emph{pick up cream cheese} &
\scriptsize \emph{pick up cream cheese} \\
\multicolumn{5}{c}{\vspace{2pt}\colorbox{orange!14}{\strut\scriptsize VLM answer at $t{=}485$: \emph{pick up the cream cheese from plate 1}}}
\end{tabular}
\caption{\textbf{Qualitative memory-management trace on RoboMemArena Task 26.}
The timeline records write and release events and the five keyframes retrieved at
$t{=}485$; \texttt{KF1}, released at $t{=}185$, is absent from the retrieved set.
This illustrative trace uses $k{=}5$.}
\label{fig:memory-trace}
\end{figure*}

Figure~\ref{fig:memory-trace} illustrates how retention and hindsight utility interact in a
RoboMemArena Task~26 rollout. The policy writes semantically indexed keyframes throughout
execution and proactively releases \texttt{KF1} at $t{=}185$. Consequently, \texttt{KF1} is absent from
the retrieval set at $t{=}485$, whereas semantically informative early frames
(\texttt{KF0}, \texttt{KF2}) persist and are retrieved alongside more recent evidence within the
fixed budget $k{=}5$. This trace provides a concrete example of selective release and later
reuse.

\vspace{\baselineskip}

\section{Proofs for the Recall-Reward Guarantees}
\label{app:proofs}

We restate the setting of the recall reward and prove the properties summarized in the
Method. These results concern the reward allocation and the induced static storage game; they do
not assert convergence of the sequential PPO procedure. Throughout, retrieval is the deterministic
top-$k$ operator of the memory bank and the low-level policy $\pi_l$ is frozen while the high-level
policy is optimized. For a subtask segment $s$, let $\mathrm{Ret}(s)$ denote the set of distinct
stored frames retrieved into context during $s$, let $Z_s\in\{0,1\}$ indicate whether $s$
succeeds, and let every retained frame incur the fixed per-high-level-step cost $c>0$ from
Eq.~\eqref{eq:high-level-reward}. A frame receives
\begin{equation}
\label{eq:app-recall}
R^{\text{recall}}(m) \;=\; \sum_{s\,:\,m\in\mathrm{Ret}(s)} \frac{\beta\,Z_s}{\lvert\mathrm{Ret}(s)\rvert}.
\end{equation}
Two structural facts are used repeatedly:

\textbf{(F1)} Conditional on a fixed event log, fixed retrieval queries and scores, deterministic
top-$k$ selection without ties, and no capacity-induced insertion or eviction changes, withholding
a frame that is \emph{not} selected in $s$ changes neither $\mathrm{Ret}(s)$ nor $Z_s$ when
$\pi_l$ is frozen.

\textbf{(F2)} Within a segment the
per-frame credit $\beta Z_s/\lvert\mathrm{Ret}(s)\rvert$ is identical across all retrieved
frames.

\noindent\textbf{Proposition 1 (bounded payout).}
\emph{For any segment $s$ with $\mathrm{Ret}(s)\neq\varnothing$, the total recall reward credited
to all frames retrieved in $s$ is:}
\[
\sum_{m\in\mathrm{Ret}(s)} \frac{\beta\,Z_s}{\lvert\mathrm{Ret}(s)\rvert} \;=\; \beta\, Z_s \;\le\; \beta,
\]
\emph{independent of $\lvert\mathrm{Ret}(s)\rvert$ and of the memory size
$\lvert\mathcal{M}\rvert$. If $\mathrm{Ret}(s)=\varnothing$, the segment emits zero recall reward.}

\begin{proof}
By (F2), each of the $\lvert\mathrm{Ret}(s)\rvert$ retrieved frames receives the same share
$\beta Z_s / \lvert\mathrm{Ret}(s)\rvert$. Summing over them:
$\sum_{m\in\mathrm{Ret}(s)} \beta Z_s/\lvert\mathrm{Ret}(s)\rvert = \beta Z_s \le \beta$.
For a fixed segment outcome $Z_s$, this total is unaffected by the number of retrieved frames.
Adding a frame dilutes the equal-share credit of incumbents from $\beta Z_s/n$ to
$\beta Z_s/(n{+}1)$; it does not increase the total recall credit for that fixed outcome. A frame
may nevertheless improve task success, which is deliberately captured through $Z_s$.
\end{proof}

\noindent\textbf{Proposition 2 (conditional non-usefulness of never-retrieved storage).}
\emph{Under (F1), let frame $m$ satisfy $m \notin \mathrm{Ret}(s)$ for all segments $s$. Then:}
\[
R^{\text{recall}}(m) = 0, \quad \text{yet} \quad
\sum_{t:\,m\in\mathcal{M}_t} c > 0.
\]
\emph{Moreover, by (F1), removing $m$ leaves $\mathrm{Ret}(s)$ and $Z_s$ unchanged for all $s$.
Hence storing $m$ is strictly dominated within this fixed-log, non-binding counterfactual.}

\begin{proof}
$R^{\text{recall}}(m)=0$ follows directly from \eqref{eq:app-recall} since the sum is empty.
By (F1), since $m$ is never selected by the deterministic retrieval operator, its presence or
absence does not affect $\mathrm{Ret}(s)$ for any $s$, and consequently does not affect any
$Z_s$. All other reward terms are unchanged. The policy that omits $m$ saves
$\sum_{t:\,m\in\mathcal{M}_t} c > 0$ in cost with identical recall and completion rewards,
yielding strictly greater return.
\end{proof}

\noindent\textbf{Proposition 3 (equal-share/Shapley equivalence under symmetry).}
\emph{Fix a segment $s$ and define the cooperative game with characteristic function
$v(S)=\Pr[\,s\text{ succeeds}\mid\text{only frames in }S\subseteq\mathrm{Ret}(s)\text{ available}]$.
If $v$ is symmetric over $\mathrm{Ret}(s)$ and $v(\varnothing)=0$, then
$\mathbb{E}[R^{\text{recall}}(m)\mid s]=\beta\,\phi_m$, where $\phi_m$ is the Shapley value of
$m$ \citep{shapley1953value}.}

\begin{proof}
For a symmetric game, the Shapley symmetry and efficiency axioms imply the equal split
$\phi_m=v(\mathrm{Ret}(s))/\lvert\mathrm{Ret}(s)\rvert$ for every player $m$. Taking
expectations in Eq.\eqref{eq:app-recall} over the segment, $\mathbb{E}[R^{\text{recall}}(m)\mid s]
=\beta\,\mathbb{E}[Z_s]/\lvert\mathrm{Ret}(s)\rvert$, and $\mathbb{E}[Z_s]=v(\mathrm{Ret}(s))$
by definition, giving $\beta\phi_m$. For asymmetric $v$, equal-share credit serves as a
surrogate allocation.
\end{proof}

\vspace{\baselineskip}

\noindent\textbf{Proposition 4 (congestion/potential structure).}
\emph{Consider the static storage game with players the candidate frames, binary actions
$x_m\in\{0,1\}$, frozen retrieval and $\pi_l$, and $Z_s$ taken at its conditional expectation
$\bar Z_s$. Let $M(x)=\{m:x_m=1\}$ denote the set of stored frames under profile $x$. Player
$m$'s utility is}
\[
u_m(x)=\sum_{s:\,m\in\mathrm{Ret}_s(M(x))}\frac{\beta\bar Z_s}{\lvert\mathrm{Ret}_s(M(x))\rvert}-c x_m .
\]
\emph{In the non-binding regime, where each segment's stored-relevant frames number at most the
retrieval budget $k$ (so storing a relevant frame joins $\mathrm{Ret}_s$ without evicting
another), this game is an exact potential game \citep{monderer1996potential} with}
\[
\Phi(x)=\sum_s \beta\bar Z_s\,H\!\bigl(\lvert\mathrm{Ret}_s(M(x))\rvert\bigr)-\sum_m c x_m,
\]
where the $n$-th harmonic number $H(n)=\sum_{j=1}^n \tfrac1j$. This harmonic term is the
reward-form analogue of Rosenthal's congestion potential \citep{rosenthal1973class}.
\begin{proof}
Fix $m$ and a profile $x_{-m}$. The cost term is separable and contributes $-c$ to both
$u_m(1,x_{-m})-u_m(0,x_{-m})$ and $\Phi(1,x_{-m})-\Phi(0,x_{-m})$. For the credit term, in the
non-binding regime storing $m$ only affects the segments for which $m$ is relevant; for each
such segment it raises the retrieved count from $n_s$ to $n_s{+}1$ without displacing any other
frame. The gain in $m$'s own utility on that segment is the share it now collects,
$\beta\bar Z_s/(n_s{+}1)$. The change in the potential's congestion term on that segment is
$\beta\bar Z_s\,[H(n_s{+}1)-H(n_s)]=\beta\bar Z_s/(n_s{+}1)$, identical. Summing over the
affected segments yields
$u_m(1,x_{-m})-u_m(0,x_{-m})=\Phi(1,x_{-m})-\Phi(0,x_{-m})$, the exact-potential condition.
When capacity binds, storing a frame evicts another from the top-$k$; the identity then holds
only up to the evicted share $\beta\bar Z_s/k$ per binding segment, so the game is a
near-potential game with that bound. Thus, in the non-binding regime, unilateral utility
improvements ascend a shared potential; the finite static storage game consequently admits a
pure-strategy equilibrium and strict better-response updates cannot cycle
\citep{monderer1996potential}. This establishes the ordered, diminishing-return congestion
structure of the recall reward.
\end{proof}

\section{Additional RoboMemArena Diagnostics}
\label{app:memory-diagnostics}

\noindent\textbf{Memory components.}
Table~\ref{tab:memory-diagnostics} reports ablations using the SFT checkpoint of \method{}.
The flat-memory ablation varies organization and retrieval together. At inference, disabling
cluster filtering retains fused top-$k$ ranking, and disabling explicit release retains FIFO
eviction ($K{=}50$). Perturbing 20\% of semantic labels reduces TSR and CSR by 8.83 and
8.11 percentage points, respectively, relative to \method{}.

\noindent\textbf{Retrieved-frame utility.}
We measure how performance changes when retrieved context is reduced.
Removing the five highest-scoring retrieved frames reduces TSR/CSR from
39.60/56.60 to 33.85/51.44 (Table~\ref{tab:memory-diagnostics}). In a separate
test, we reran originally successful segments with one, two, or three
randomly masked retrieved frames. Rerun success was 93.5\%, 91.2\%, and
88.1\%, respectively.

\begin{table}[!t]
\centering
\begin{tabular}{lrr}
\toprule
Condition & TSR (\%) & CSR (\%) \\
\midrule
No memory & 23.50 & 43.60 \\
\method{} & 39.60 & 56.60 \\
\midrule
Flat memory & 31.54 & 48.91 \\
20\% of labels perturbed & 30.77 & 48.49 \\
No cluster filtering & 35.77 & 51.66 \\
No explicit release & 37.31 & 53.91 \\
\midrule
Leave 1 out & 37.69 & 54.49 \\
Leave 2 out & 37.31 & 53.40 \\
Leave 3 out & 36.92 & 53.97 \\
Leave 4 out & 34.23 & 51.83 \\
Leave 5 out & 33.85 & 51.44 \\
\bottomrule
\end{tabular}
\caption{\textbf{Additional RoboMemArena ablations.} Results are point estimates in the SFT
setting. The no-memory and unmodified \method{} rows repeat the corresponding means
in Table~\ref{tab:robomemarena} for reference.}
\label{tab:memory-diagnostics}
\end{table}

\noindent\textbf{Memory-bank statistics.}
Full RL retains 25.61 frames on average, between \method{} (21.10) and segment-only RL
(29.94), and writes and releases on fewer high-level calls than either baseline
(Table~\ref{tab:memory-bank-stats}). Full and segment-only RL pass similar numbers of
retrieved frames to the VLM (8.78 and 8.80 per call, respectively). Inference latency
ranges from 2.43 to 2.56~s across the three variants.

\begin{table}[!t]
\centering
\setlength{\tabcolsep}{4pt}
\begin{tabular}{@{}lrrr@{}}
\toprule
Metric & \method{} & + RL$_{\text{Seg}}$ & + RL$_{\text{Seg+Mem}}$ \\
\midrule
Stored keyframes & 21.10 & 29.94 & 25.61 \\
Write calls (\%) & 44.62 & 55.47 & 38.60 \\
Release calls (\%) & 8.11 & 9.10 & 6.44 \\
Keyframes retrieved/call & 7.30 & 8.80 & 8.78 \\
Inference latency (s) & 2.43 & 2.56 & 2.50 \\
Retrieval fallback (\%) & 3.4 & 2.5 & 2.9 \\
Semantic clusters & 8.1 & 9.8 & 8.4 \\
\bottomrule
\end{tabular}
\caption{\textbf{RoboMemArena memory statistics.} Storage is capped at $K{=}50$.
Retrieved keyframes count the historical keyframes passed to the VLM, up to $k{=}10$ per call.
Write and release rates count high-level calls containing the operation.}
\label{tab:memory-bank-stats}
\end{table}

\end{document}